\pdfoutput=1
\documentclass{article}

\usepackage{microtype}
\usepackage{graphicx}
\usepackage{subcaption}
\usepackage{booktabs}
\usepackage{multirow}
\usepackage{xcolor}
\usepackage{hyperref}

\usepackage[preprint]{icml2027}
\usepackage{amsmath}
\usepackage{amssymb}
\usepackage{mathtools}
\usepackage{amsthm}
\usepackage[capitalize,noabbrev]{cleveref}

\newcommand{\uniduplex}{\texorpdfstring{\textsc{OmniRUA}}{OmniRUA}}
\usepackage{enumitem}
\setlist[itemize]{leftmargin=1.05em,itemsep=0.8pt,topsep=1.0pt,parsep=0pt}
\setlist[enumerate]{leftmargin=1.15em,itemsep=0.8pt,topsep=1.0pt,parsep=0pt}
\AtBeginDocument{\setlength{\abovedisplayskip}{3.5pt}\setlength{\belowdisplayskip}{3.5pt}}

\icmltitlerunning{OmniRUA: A Unified Model for Real-Time and Full-Duplex Robot-Use Agents}

\begin{document}

\twocolumn[
  \icmltitle{OmniRUA: A Unified Model for Real-Time and Full-Duplex Robot-Use Agents}

  \icmlsetsymbol{lead}{\textdagger}

  \begin{icmlauthorlist}
    \icmlauthor{Yixiang Zhu}{hkust,onerobotics}
    \icmlauthor{Chenxi Xu}{hkust}
    \icmlauthor{Jiangtao Xu}{onerobotics}
    \icmlauthor{Yonghan Jiang}{onerobotics}
    \icmlauthor{Ruilong Wu}{hkust}
    \icmlauthor{Yusong Hu}{onerobotics,lead}
    \icmlauthor{Xinyu Chen}{hkust}
  \end{icmlauthorlist}

  \icmlaffiliation{hkust}{The Hong Kong University of Science and Technology (Guangzhou)}
  \icmlaffiliation{onerobotics}{OneRobotics}
  \icmlkeywords{Full-Duplex Foundation Models, Omni-Modal Models, Continuous-Time Inference, Early Exit, Streaming Audio, KV Cache, Embodied Agents}

  \vskip 0.04in
  \centerline{\footnotesize\textbf{Project Page:} \href{https://boss-server-ops.github.io/OmniRUA-Page/}{\texttt{boss-server-ops.github.io/OmniRUA-Page}} \;\textbar\; \textbf{Code:} \href{https://github.com/boss-server-ops/OmniRUA}{\texttt{github.com/boss-server-ops/OmniRUA}} \;\textbar\; \textbf{Models:} \href{https://huggingface.co/heart666888/OmniRUA-9B}{\texttt{9B}} / \href{https://huggingface.co/heart666888/OmniRUA-27B}{\texttt{27B}}}
  \vskip 0.08in
]

\printAffiliationsAndNotice{\textsuperscript{\textdagger}Project lead. }

\begin{abstract}
Multimodal foundation models still operate in a stop-and-wait, half-duplex cycle, staying blind and deaf between requests. Chaining separate speech, vision, and planning models fragments shared context and compounds noisy transcription errors, whereas running every layer on every frame is too slow and grows key-value (KV) caches linearly. Unifying continuous monitoring, native speech interruption, and bounded memory inside one model causes three failures: unstable speech training from mismatched modality scales, incomplete KV caches when early exit skips upper layers, and falsely claiming unspoken words were said. We introduce \uniduplex, a unified hybrid vision-language model combining a vocabulary-anchored speech bridge with token-gated adapters that preserve non-audio outputs, mid-depth early exit with asynchronous KV backfill, and $O(1)$ tiered memory with interruption rollback. Across 12 unseen bilingual audio tests, \uniduplex-27B beats external ASR pipelines by +13.7 to +27.5 points on noisy 10~dB English commands with 100\% Xiangqi recall and zero false stops. Asynchronous backfill speeds up 8K-token foreground prefill by $3.8$--$5.8\times$ on B200, while single-GPU \uniduplex-9B monitors at 27--35~Hz on one RTX~5090, issues an arm-halt command in 57--85~ms, and reaches 86.7\%--100.0\% success (167/180 trials) across six live 1.0$\times$ tabletop tasks.
\end{abstract}

\section{Introduction}
\label{sec:intro}

\begin{figure*}[t]
\centering
\includegraphics[width=\textwidth]{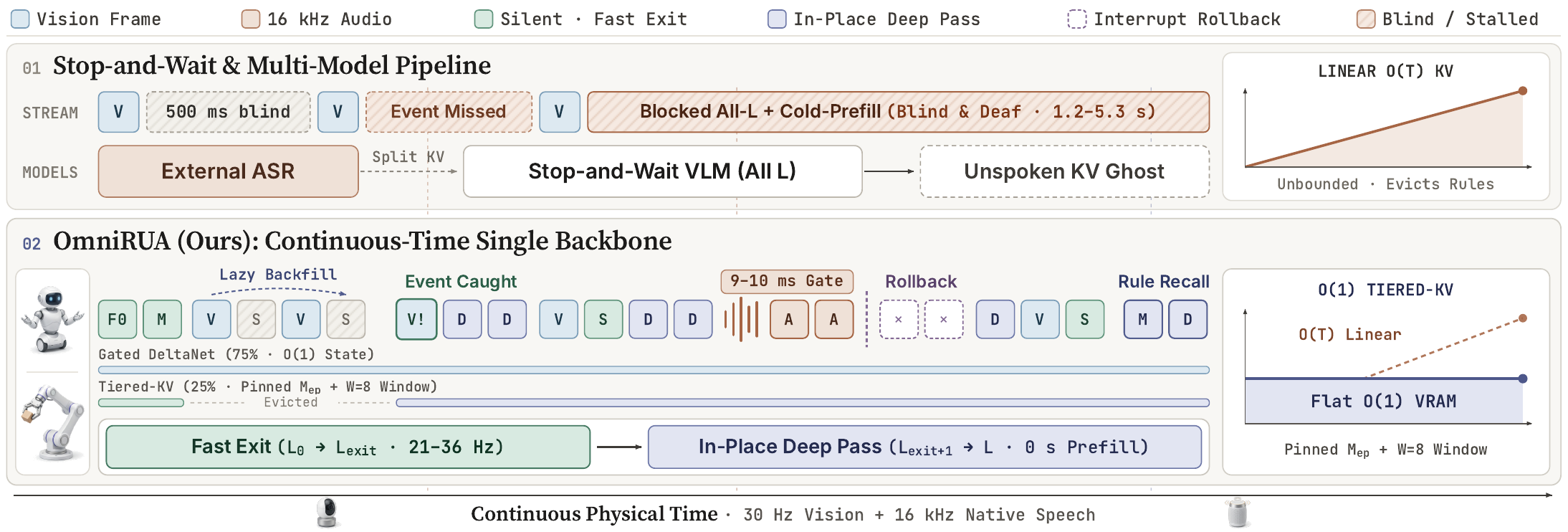}
\caption{\textbf{Stop-and-Wait Inference vs.\ Continuous-Time Full-Duplex Execution.} Multi-model pipelines suffer split state, 500~ms blind gaps that miss sudden events, noisy ASR handoffs, and $O(T)$ KV growth. \uniduplex\ processes vision frames \texttt{V} and event frames \texttt{V!}, 16~kHz audio \texttt{A}, and pinned memory \texttt{F0} and \texttt{M} inside one hybrid backbone. Routine frames exit early (\texttt{S}). Lazy KV Backfill prepares the retained prefix for a triggered Deep Pass (\texttt{D}). Tiered-KV bounds the retained prefix. Barge-In Rollback discards unspoken tokens \texttt{$\times$} on interruption.}
\label{fig:timeline}
\end{figure*}

Modern multimodal foundation models still operate in a \emph{stop-and-wait}, half-duplex cycle~\citep{driess2023palme,brohan2023rt2,kim2024openvla,black2024pi0}. Each turn waits for a full prompt, runs all $L$ layers synchronously, outputs a plan, and stays blind and deaf until the next request. Physical environments never pause while a robot moves. Consider a robotic arm playing Xiangqi with a human. At the start of the game, the user instructs the robot to place captured pieces in the left tray. Minutes later, while the arm is moving a captured piece, the piece may slip from the gripper, or the user may interrupt with ``Stop! Use the tray I mentioned.'' Responding appropriately requires the robot to continuously monitor the grasp, listen for spoken interruptions, and recall earlier instructions, all while executing its current action. We target such \emph{full-duplex execution} with 20--30~Hz visual monitoring, millisecond-scale speech interruption, and bounded working memory.

Prior work has explored two main approaches to enabling full-duplex robot control (Figure~\ref{fig:timeline}, top). Modular systems combine a slow planner with an external automatic speech recognition (ASR) system~\citep{radford2023whisper} and a separate 2~Hz visual observer~\citep{bu2024robodual,shi2025hirobot,chen2025fastinslow,black2025rtc,zhu2026liverua}. Splitting modules across processes leaves 500~ms blind gaps that miss slips, adds ASR latency and transcription errors, and causes 1.15--1.69~s cold-restart stalls upon interruption~\citep{zhu2026liverua}. Unified streaming architectures process video and audio in a single model~\citep{xu2025qwen25omni,fu2025vita15,wang2025mmduet,qian2025dispider}. However, running all layers per frame is too slow for 20--30~Hz control. Adapting a pretrained vision-language model to understand speech can also degrade visual monitoring. Retaining all video tokens also requires $O(T)$ key-value (KV) cache space over $T$ frames, while sliding-window eviction~\citep{xiao2024streamingllm,zhang2025flashvstream} can discard earlier rules.

Our goal is to run one pretrained multimodal backbone as a continuous-time, full-duplex agent on one GPU, covering perception, spoken interruption, memory, and planning without an external ASR or second observer. Hybrid backbones pairing fixed-state recurrent layers~\citep{yang2025gateddeltanet} with sparse attention layers fit well because only attention layers grow KV caches. Still, unifying fast monitoring, speech interruption, and bounded memory inside one model is hard because naive streaming breaks shared features and caches across modalities, depth, and time.

First, we find that visual embeddings have $50.9$ times the root-mean-square (RMS) magnitude of text embeddings. Matching speech features to the text RMS produces a Layer-0 input gradient norm $17.7$ times that obtained by matching the visual RMS. Second, early exit~\citep{schuster2022calm,elhoushi2024layerskip} speeds up monitoring, but full-depth replanning requires upper-layer states for any tokens retained at the exit layer. Third, a sliding window bounds cache growth but can evict earlier instructions. Interruptions can also leave unspoken tokens in the cache, leading to false confirmations.

To address these challenges, we propose \uniduplex, a unified model for real-time, full-duplex robot control (Figure~\ref{fig:timeline}, bottom). We design \mbox{\emph{CTCAudioBridge}} to align 16~kHz speech with frozen word embeddings via Connectionist Temporal Classification. Our speech adapter, \mbox{\emph{AudioExpertLoRA}}, activates only on audio tokens, preserving the backbone's outputs on non-audio inputs. To accelerate monitoring, we pair \mbox{\emph{Fast Exit}}, which stops processing routine frames at mid-depth, with \mbox{\emph{Lazy KV Backfill}}, which asynchronously fills missing upper-layer KV entries before replanning. \mbox{\emph{Tiered-KV Memory}} pins task instructions and evicts older frames to keep the retained state $O(1)$ in stream length. When the user interrupts, \mbox{\emph{Barge-In Rollback}} replaces the unspoken suffix in the dialogue history with an interruption marker. Returning to our Xiangqi scenario, single-GPU \uniduplex-9B monitors at 27--35~Hz on one RTX~5090 (up to 39~Hz on B200), gates speech in 8--10~ms, issues an arm-halt command in 57--85~ms while keeping earlier rules, and replans in 0.31--1.07~s with no external ASR.

Our contributions are fourfold.
\begin{itemize}
    \item \textbf{Unified Full-Duplex Architecture.} \uniduplex\ integrates continuous visual monitoring, native speech understanding, and bounded working memory in a single hybrid backbone for real-time robot control.
    \item \textbf{Zero-Regression Speech Integration.} We trace training instability to a mismatch in embedding scales. Our vocabulary-anchored speech bridge and token-gated adapters preserve the backbone's outputs on non-audio inputs in exact arithmetic.
    \item \textbf{Efficient and Consistent Streaming.} Asynchronous KV backfill restores missing states after early exit, accelerating 8K-token foreground prefill by $3.8$--$5.8\times$ on B200 over full recomputation. Tiered caching bounds active memory, and rollback discards unspoken tokens.
    \item \textbf{Simulation and Real-Robot Validation.} We test bilingual command recognition in noise, evaluate control on LIBERO-Live and RUABench, and demonstrate real-time full-duplex control on six physical tabletop tasks.
\end{itemize}

\section{Related Work}
\label{sec:related}

\paragraph{Streaming Perception and Robot Control.}
Robot control methods range from language-based planners~\citep{ahn2022saycan,liang2023code,huang2023voxposer,ren2023knowno} to vision-language-action (VLA) policies~\citep{driess2023palme,brohan2023rt2,kim2024openvla,black2024pi0,black2025pi05,bjorck2025groot,shukor2025smolvla} evaluated on benchmarks such as LIBERO~\citep{liu2023libero}. To respond during execution, dual-system agents pair a slow planner with a fast controller or asynchronous observer~\citep{bu2024robodual,shi2025hirobot,chen2025fastinslow,black2025rtc,zhu2026liverua}, while recent active-monitoring and budgeted-replanning methods trigger recovery or prune context on demand~\citep{li2026sentinelvla,liu2026brace}. Streaming video models support proactive dialogue~\citep{wang2025mmduet,wang2026mmduet2,qian2025dispider} and retain visual or audiovisual context over long streams~\citep{zhang2025flashvstream,sun2026videosalmonns}. \uniduplex\ uses one hybrid backbone to monitor the scene and replan in response to visual changes or spoken interruptions.

\paragraph{Full-Duplex Speech and Omni-Modal Models.}
End-to-end speech models~\citep{xie2024miniomni,fang2024llamaomni,wang2025freezeomni} process audio directly without a separate ASR stage~\citep{radford2023whisper,shi2026qwen3asr}. Moshi~\citep{defossez2024moshi} supports full-duplex dialogue, and MoshiRAG~\citep{chien2026moshirag} adds asynchronous retrieval. VITA-1.5~\citep{fu2025vita15} and Qwen-Omni~\citep{xu2025qwen25omni,xu2025qwen3omni} integrate speech and vision in a single model. To add speech understanding without changing the backbone's outputs on non-audio inputs, \uniduplex\ uses CTC~\citep{graves2006ctc} to align speech with frozen word embeddings and activates adapters only on audio tokens.

\paragraph{Adaptive Depth and Cache Management.}
Early-exit methods skip upper layers on routine inputs~\citep{schuster2022calm,elhoushi2024layerskip,lei2026thinkless}. FREE~\citep{bae2023free} uses parallel decoding to synchronize shallow and deep states. Other methods allocate additional computation to latent reasoning at test time~\citep{dehghani2019universal,hao2024coconut,geiping2025latent,saunshi2025looped}. We compare early exit and layer repetition within one backbone. KV eviction, decoupled caching, and partitioned streaming VLA caches~\citep{xiao2024streamingllm,zhang2023h2o,li2024snapkv,pang2026decouple,guo2026reflex} reduce attention memory, while Gated DeltaNet~\citep{yang2025gateddeltanet} maintains a fixed-size recurrent state. \uniduplex\ leaves recurrent state unchanged for discarded frames and asynchronously backfills missing KV entries for retained tokens before replanning.

\section{Method}
\label{sec:method}

\begin{figure*}[t]
\centering
\includegraphics[width=\textwidth]{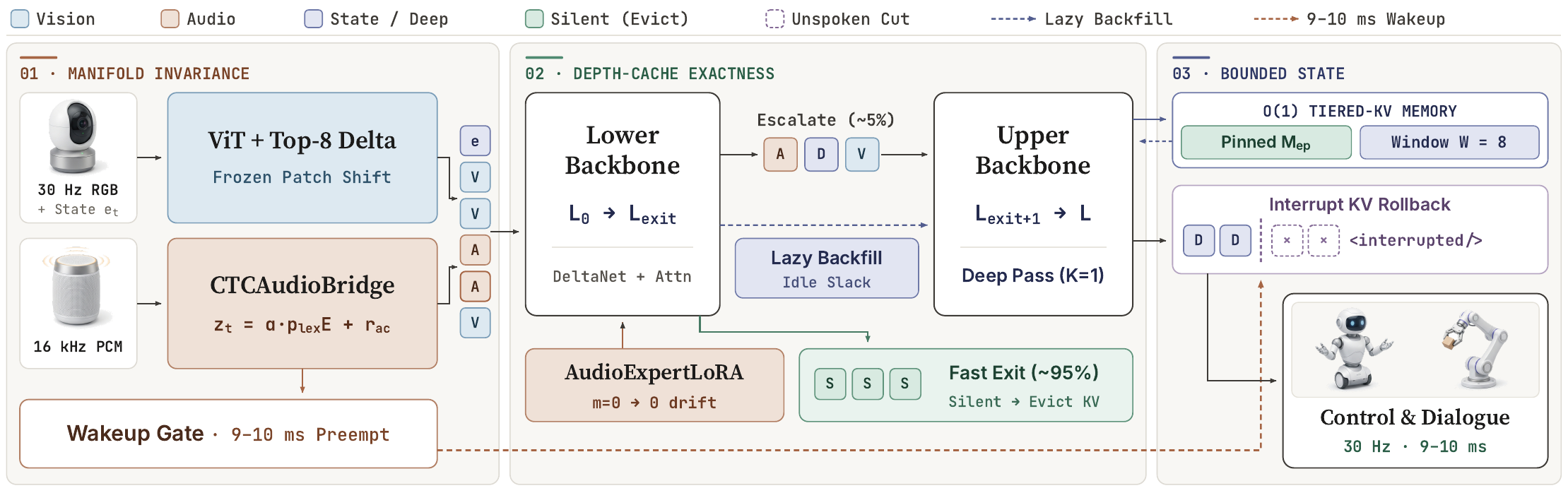}
\caption{\textbf{\uniduplex\ Continuous-Time Architecture.} Streams interleave robot state \texttt{e}, vision \texttt{V}, and audio \texttt{A}. \textbf{Native Speech Bridging} aligns 16~kHz speech via \texttt{CTCAudioBridge} and token-gated \texttt{AudioExpertLoRA} with $m{=}0$ on non-audio tokens for zero visual drift and 9--10~ms wakeup gating. \textbf{Fast Exit} stops routine frames \texttt{S} at $L_{\text{exit}}$. \textbf{Lazy KV Backfill} prepares the retained prefix for a subsequent Deep Pass \texttt{D}. \textbf{Tiered-KV Memory} retains task instructions and recent frames. \textbf{Barge-In Rollback} replaces the unspoken suffix \texttt{$\times$} with \texttt{<interrupted/>}.}
\label{fig:arch}
\end{figure*}

In \uniduplex, continuous perception, spoken interaction, and planning share a pretrained hybrid vision-language backbone. As illustrated in Figure~\ref{fig:arch}, the model processes the current camera frame, robot state, and optional 16~kHz audio at each step. For routine frames, \emph{Fast Exit} stops computation at an intermediate layer. Visual anomalies or spoken commands trigger a \emph{Deep Pass} through the remaining layers to respond or replan (Section~\ref{sec:state_machine}). Token-gated speech adaptation preserves the backbone's outputs on non-audio inputs (Section~\ref{sec:inv1}). Asynchronous backfill prepares upper-layer states for the retained context before replanning (Section~\ref{sec:inv2}). Tiered caching bounds active memory at $O(1)$, while rollback discards unspoken tokens upon interruption (Section~\ref{sec:inv3}).

\subsection{Full-Duplex Model Architecture}
\label{sec:state_machine}

\paragraph{Backbone Architecture.}
We instantiate the backbone $f_\theta$ with Qwen3.5-9B ($L=32$) or Qwen3.5-27B ($L=64$)~\citep{qwen2026qwen35}. Each group of four layers comprises three Gated DeltaNet layers~\citep{yang2025gateddeltanet} with fixed-size recurrent states and one full-attention layer. A frozen Vision Transformer (ViT) encodes RGB frames. The Qwen3-Omni audio encoder~\citep{xu2025qwen3omni} has 648M parameters in our implementation and maps 0.5~s audio chunks to features at 12.5~Hz.

\paragraph{State Representation.}
At step $t$, the agent observes $\mathbf{x}_t=(I_t,a_t,e_t)$, where $I_t$ is an RGB frame, $a_t$ is optional 16~kHz audio, and $e_t$ records the active motion primitive, execution progress, end-effector pose, and grasp state. The agent updates its internal state $\mathcal{S}_t$ and produces an optional output $y_t$ according to
\begin{equation}
    \begin{aligned}
        (\mathcal{S}_t,y_t) &= \mathcal{T}_\theta(\mathcal{S}_{t-1},\mathbf{x}_t), \\
        \mathcal{S}_t &= \bigl(\mathcal{M}_{\text{ep}},\, \mathcal{M}_{\text{sens}},\, \mathcal{K}_t,\, g_t\bigr).
    \end{aligned}
    \label{eq:state_tuple}
\end{equation}
Episodic memory $\mathcal{M}_{\text{ep}}$ retains user instructions and safety rules, while $\mathcal{M}_{\text{sens}}$ holds the latest $W$ retained frames. The inference state $\mathcal{K}_t$ comprises the attention KV cache and DeltaNet recurrent states. Section~\ref{sec:inv3} describes how we bound the memory footprint of $\mathcal{S}_t$ in Eq.~\eqref{eq:state_tuple} independently of stream length.

\paragraph{Adaptive-Depth Execution.}
At layer $L_{\text{exit}}$ (20 for 9B and 32 for 27B), the agent selects a route $g_t$ that determines the foreground inference depth
\[
    D_t = \begin{cases}
        L_{\text{exit}}, & g_t = \text{Silent}, \\
        L, & g_t \in \{\text{Speak},\text{Preempt},\text{Act}\}.
    \end{cases}
\]
\emph{Fast Exit} discards routine frames without updating $\mathcal{K}_t$. Spoken commands or confirmed visual anomalies can trigger a full-depth \emph{Deep Pass} to generate a reply or robot control code. The depth $D_t$ excludes background prefill of the retained context (Section~\ref{sec:inv2}).

\subsection{Vocabulary-Anchored Speech Adaptation}
\label{sec:inv1}

\paragraph{Modality Scale Mismatch.}
At Layer~0 of the pretrained backbone, we observed that the RMS magnitude of visual embeddings was $50.9$ times that of text embeddings (Section~\ref{sec:exp_depth}). RMSNorm makes gradients sensitive to the scale of projected speech. For a fixed input direction and negligible stability term $\epsilon$,
\begin{equation}
    \left\|\frac{\partial\,\mathrm{RMSNorm}(\mathbf{x})}{\partial \mathbf{x}}\right\|_2 \propto \frac{1}{\mathrm{RMS}(\mathbf{x})}.
    \label{eq:rmsnorm_jac}
\end{equation}
For identical projected audio features, the Layer-0 input gradient norm at the text scale was $17.7\times$ that at the visual scale (Figure~\ref{fig:results_panel}(a)). Rescaling alone provides no supervision for aligning speech frames with tokens.

\paragraph{Vocabulary-Anchored Speech Bridging.}
\emph{CTCAudioBridge} uses the backbone's frozen vocabulary embeddings to represent lexical content and a continuous residual to retain acoustic cues. A four-layer Transformer maps the audio encoder outputs to contextual features $\mathbf{h}_i$. For each frame $i$, a learned projection and the frozen language model head $\mathbf{W}_{\text{lm}}$ produce token logits. A separate linear head predicts the blank logit. A connectionist temporal classification (CTC) loss~\citep{graves2006ctc} aligns the framewise predictions with the transcript.

A joint softmax gives the blank probability $p_{\text{blank}}(i)$ and token probabilities $\mathbf{p}_{\text{lex}}(i)$, which we use without renormalization. The scaled model retains frames whose non-blank probability $1-p_{\text{blank}}(i)$ exceeds $\tau_{\text{keep}}=0.15$, allowing multiple frames to represent the same token. Each retained frame enters Layer~0 as
\begin{equation}
    \mathbf{z}_i = \underbrace{\alpha_{\text{lex}}\,\mathbf{p}_{\text{lex}}(i)\,\mathbf{E}_{\text{vocab}}}_{\text{Lexical embedding}} + \underbrace{\mathbf{r}_{\text{ac}}(i)}_{\text{Acoustic residual}}.
    \label{eq:ctc_bridge}
\end{equation}
Here, $\mathbf{E}_{\text{vocab}}$ is the frozen embedding table and $\alpha_{\text{lex}}$ is a learned scalar. A two-layer MLP with a GELU activation maps $\mathbf{h}_i$ to $\mathbf{r}_{\text{ac}}(i)$. Together, the scalar and residual in Eq.~\eqref{eq:ctc_bridge} let the bridge learn its output scale. Appendix Table~\ref{tab:app_bridge5} isolates the contribution of the acoustic residual.

\paragraph{Token-Gated Speech Adaptation.}
We fine-tune the top eight audio encoder layers while freezing the vision-language backbone. For a frozen projection $\mathbf{W}_0$, \emph{AudioExpertLoRA} gates the low-rank update~\citep{hu2022lora} to produce
\begin{equation}
    \mathbf{y} = \mathbf{W}_0 \mathbf{x} + m\,\frac{\alpha}{r}\mathbf{B}\mathbf{A}\mathbf{x}, \qquad r=64,\quad \alpha=128.
    \label{eq:gated_lora}
\end{equation}
Here, $\mathbf{A}$ and $\mathbf{B}$ are trainable, and the gate is set to $m=1$ for audio tokens and $m=0$ otherwise. For any input containing only visual and text tokens, the adapter term in Eq.~\eqref{eq:gated_lora} vanishes at every layer. Given the same initial cache state and execution path, the adapted and original backbones therefore produce identical hidden states, cache updates, and outputs in exact arithmetic. In a text-only test with caching disabled, we observed a maximum absolute logit difference of zero.

During generation, a two-layer acoustic gate screens each 0.5~s chunk for speech. A semantic verifier at the early-exit layer then uses the multimodal context to determine whether to interrupt, with a shared threshold $\tau=0.50$ for English and Mandarin.

\subsection{Adaptive-Depth Inference with Lazy KV Backfill}
\label{sec:inv2}

\paragraph{Spatially Aware Fast Exit.}
Global pooling can obscure local motion such as a slipping Xiangqi piece. To capture both abrupt and cumulative changes, we compare each frame with the previous frame and the first frame of the episode. Let $F_t^{(p)}\in\mathbb{R}^H$ be the frozen visual encoder's feature for patch $p$. For each reference $r\in\{t-1,0\}$, we rank the $P$ patches by change magnitude and average the top $M=\min(8,P)$ difference vectors,
\begin{equation}
\begin{aligned}
    \Delta_{t,r}^{(p)} &= F_t^{(p)}-F_r^{(p)}, \\
    \mathcal{I}_{t,r} &= \operatorname{TopK}_{p}\bigl(\|\Delta_{t,r}^{(p)}\|_2,M\bigr), \\
    \mathbf{d}_{t,r} &= \frac{1}{M}\sum_{p\in\mathcal{I}_{t,r}}\Delta_{t,r}^{(p)}.
\end{aligned}
\label{eq:spatial_change}
\end{equation}
At $L_{\text{exit}}$, let $\hat{\mathbf h}_t$ and $\hat{\mathbf d}_{t,r}$ denote the layer-normalized last-token state and change vectors from Eq.~\eqref{eq:spatial_change}. A residual MLP ($3H\!\to\!512\!\to\!4$, GELU) adjusts the four logits of a linear classifier $C$,
\begin{equation}
    \boldsymbol{\ell}_t = C(\hat{\mathbf{h}}_t) + \mathrm{MLP}([\hat{\mathbf{h}}_t,\hat{\mathbf{d}}_{t,t-1},\hat{\mathbf{d}}_{t,0}]).
    \label{eq:spatial_exit}
\end{equation}
During monitoring, the exit head masks the \text{Act} logit (used during action generation) and applies softmax to the remaining three logits in Eq.~\eqref{eq:spatial_exit} (\text{Silent}, \text{Speak}, \text{Preempt}). Visual anomalies confirm when \text{Preempt} reaches $\tau_{\text{vis}}=0.70$ on two consecutive frames (per-table thresholds in Appendix Table~\ref{tab:app_depth3seed}). Speech can interrupt on the first qualifying chunk.

\paragraph{Lazy KV Backfill.}
Routine frames exit with \texttt{use\_cache=False} and require no backfill. For a retained prefix $\mathbf X_{1:T}$, such as a task instruction and its context (Section~\ref{sec:inv3}), we split prefill at $L_{\text{exit}}$. We cache the lower-layer states and save the exit activations $\mathbf{H}^{(L_{\text{exit}})}_{1:T}$. The upper layers have not processed these tokens, while earlier cache entries remain intact.

Between frames, a background CUDA stream processes the saved activations in causal order to populate the upper attention caches and update the DeltaNet convolutional and recurrent states. A \emph{Deep Pass} synchronizes on a CUDA event before reading these states, waiting only for unfinished work. Multi-token queries carry both DeltaNet states forward.

\paragraph{Equivalence and Complexity.}
For a fixed prefix, initial state, token positions, and causal mask, backfill and full prefill apply the same upper layers to identical exit activations. In exact arithmetic,
\begin{equation}
    \mathcal{K}^{\mathrm{split}}(\mathbf{X}_{1:T}) = \mathcal{K}^{\mathrm{full}}(\mathbf{X}_{1:T}).
    \label{eq:backfill_state}
\end{equation}
Section~\ref{sec:exp_func} reports BF16 logit errors relative to Eq.~\eqref{eq:backfill_state} and wait times.

Backfill moves upper-layer prefix computation to the background. For a $q$-token query, reusing the completed prefix reduces foreground work from $O(T+q)$ to $O(q)$ per recurrent layer and from $O((T+q)^2)$ to $O(q(T+q))$ per attention layer. With bounded $T$ and $q$, both costs are $O(q)$ per layer.

\subsection{Bounded Memory and Barge-In Rollback}
\label{sec:inv3}

\paragraph{Tiered-KV Memory.}
Episodic memory $\mathcal{M}_{\text{ep}}$ pins the goal and safety rules within a $B$-token budget, evicting the oldest unpinned event first. Visual memory $\mathcal{M}_{\text{sens}}$ keeps the latest $W$ selected frames of at most $V$ tokens each. After $F$ frames, the retained prefix length satisfies
\begin{equation}
    T_F \le B + V\min(F,W) \le B + VW.
    \label{eq:retained_prefix_bound}
\end{equation}
By Eq.~\eqref{eq:retained_prefix_bound}, attention KV and DeltaNet states occupy $O(1)$ space in $F$ for fixed budgets. For $B=256$ and $V=128$, the prefix is bounded by 1,280 tokens at $W=8$ and 512 at $W=2$ (Appendix Table~\ref{tab:app_kv}).

\paragraph{Barge-In Rollback.}
Decoding can outpace speech playback. If playback of a generated reply $y_{1:g}$ stops after token $s<g$, we retain $y_{1:s}$ and replace the unspoken suffix $y_{s+1:g}$ with \texttt{<interrupted/>}. Cache reuse requires truncating attention KV entries and restoring the DeltaNet convolutional and recurrent states to the same boundary before processing the marker. Section~\ref{sec:exp_func} evaluates this history update at a known clause boundary.

\section{Experiments}
\label{sec:experiments}

Our experiments evaluate five questions: whether native speech bridging outperforms external ASR and omni-modal baselines under noise, how Layer-0 scale alignment and mid-depth early exit affect speed and accuracy, whether each cache mechanism is necessary and whether repeating upper layers brings any gain, how single-GPU precision scaling transfers to closed-loop simulation, and how the unified model performs across six live robot tasks on one RTX~5090. Across these tests, we measure English word error rate (WER), Chinese character error rate (CER), mean per-turn content-word F1 on spoken commands, anomaly-detection F1 on visual streams, recall and false-alarm rate (FPR), latency, VRAM, and closed-loop success rate (SR).

\subsection{Native Bilingual Audio vs.\ External ASR and Omni-Modal Baselines}
\label{sec:exp_audio}

\begin{table*}[t]
\centering
\caption{\textbf{Native 16~kHz Bilingual Speech vs.\ External ASR Pipelines and Omni-Modal Baselines ($\tau=0.50$).} Bold marks the single best system per column. General omni-modal and ASR models lead clean dictation, whereas \uniduplex\ leads wakeup speed ($4.3$--$8.2\times$ faster), noisy mid-motion robot commands, Xiangqi control, and noise rejection with zero non-audio drift. EN Robot F1 reports mean per-turn content-word F1 over 44 commands (Appendix Section~\ref{sec:app_audio_details}); parentheses in Noise FPR count raw ASR hallucinations out of 100 clips.}
\label{tab:audio_main}
\vskip 0.02in
\resizebox{0.99\textwidth}{!}{%
\begin{tabular}{lccccccccccc}
\toprule
\textbf{System (Unified 12-Split Audio Suite)} & \textbf{Wake / ASR} & \textbf{VRAM} & \textbf{EN Cln} & \textbf{ZH Cln} & \textbf{EN Robot} & \textbf{EN Robot} & \textbf{ZH Robot} & \textbf{Xiangqi} & \textbf{Xiangqi} & \textbf{Noise} & \textbf{Non-Audio} \\
 & \textbf{(ms) $\downarrow$} & \textbf{(GB) $\downarrow$} & \textbf{WER $\downarrow$} & \textbf{CER $\downarrow$} & \textbf{Clean F1} & \textbf{10\,dB F1} & \textbf{10\,dB KW/FPR} & \textbf{Clean KW/FPR} & \textbf{10\,dB KW/FPR} & \textbf{FPR (Hal.)} & \textbf{Vis.\ Drift} \\
\midrule
\texttt{Whisper-v3-turbo} $\to$ Fast-RUA-9B & 38.57 & 19.07 & 6.34\% & 8.79\% & 6.35\% & 1.90\% & 0.0\% / 0\% & 0.0\% / 0\% & 3.1\% / 0\% & 0/100 (33) & -- \\
\texttt{Whisper-v3-turbo} $\to$ Fast-RUA-27B & 38.57 & 52.49 & 6.34\% & 8.79\% & 31.43\% & 27.50\% & 95.0\% / 0\% & 78.1\% / 0\% & 78.1\% / 0\% & 0/100 (33) & -- \\
\texttt{Qwen3-ASR-1.7B} $\to$ Fast-RUA-9B & 73.96 & 21.94 & 5.47\% & 1.19\% & 0.83\% & 2.05\% & 0.0\% / 0\% & 0.0\% / 0\% & 0.0\% / 0\% & 0/100 (49) & -- \\
\texttt{Qwen3-ASR-1.7B} $\to$ Fast-RUA-27B & 73.96 & 55.37 & 5.47\% & 1.19\% & 26.12\% & 16.31\% & 75.0\% / 0\% & 87.5\% / 0\% & 46.9\% / 0\% & 0/100 (49) & -- \\
\midrule
\texttt{Whisper-v3-turbo} $\to$ Ours-27B (text) & 35.93 & 52.47 & 6.34\% & 8.79\% & 88.73\% & 72.40\% & 90.0\% / 0\% & 81.3\% / 0\% & 81.3\% / 0\% & 0/100 (32) & -- \\
\texttt{Qwen3-ASR-1.7B} $\to$ Ours-9B (text) & 68.94 & 21.33 & 5.47\% & 1.19\% & 87.34\% & 89.93\% & 90.0\% / 0\% & 90.6\% / 0\% & 90.6\% / 0\% & 4/100 (50) & -- \\
\texttt{Qwen3-ASR-1.7B} $\to$ Ours-27B (text) & 68.94 & 54.76 & 5.47\% & 1.19\% & 80.73\% & 86.13\% & 91.3\% / 0\% & 96.1\% / 0\% & 93.8\% / 0\% & 0/100 (50) & -- \\
\texttt{Qwen2.5-Omni-7B} & 30.26 & \textbf{16.70} & 6.13\% & 0.78\% & 0.00\% & 0.00\% & 5.0\% / 0\% & 0.0\% / 0\% & 3.1\% / 0\% & 0/100 (0) & -- \\
\texttt{Qwen3-Omni-30B-A3B} & 66.28 & 59.10 & \textbf{3.37\%} & \textbf{0.61\%} & 26.13\% & 23.66\% & \textbf{100\% / 0\%} & 87.5\% / 0\% & 84.4\% / 0\% & 0/100 (0) & -- \\
\midrule
\uniduplex-9B (BF16) & 8.46 & 20.20 & 7.74\% & 3.82\% & 98.21\% & 97.18\% & 85.0\% / 0\% & 100\% / 0\% & 100\% / 0\% & 0/100 (0) & \textbf{0.0} \\
\textbf{\uniduplex-27B (BF16)} & \textbf{8.43} & 54.23 & 6.88\% & 4.20\% & \textbf{99.55\%} & \textbf{99.85\%} & 95.0\% / 0\% & \textbf{100\% / 0\%} & \textbf{100\% / 0\%} & 0/100 (0) & \textbf{0.0} \\
\bottomrule
\end{tabular}%
}
\end{table*}

We train \texttt{CTCAudioBridge}, the top-8 audio-encoder layers, and rank-64 token-gated \texttt{AudioExpertLoRA} on roughly 2,100~h of bilingual speech combining LibriSpeech~\citep{panayotov2015librispeech}, AISHELL-1~\citep{bu2017aishell}, WenetSpeech~\citep{zhang2022wenetspeech}, MUSAN noise~\citep{snyder2015musan}, room reverb, and 12.5\% embodied interaction replay (scaling ablations in Appendix Table~\ref{tab:app_v4_scale}). We benchmark against \texttt{Whisper-large-v3-turbo}~\citep{radford2023whisper,openai2024whisperturbo}, \texttt{Qwen3-ASR-1.7B}~\citep{shi2026qwen3asr}, end-of-utterance \texttt{Qwen2.5-Omni-7B}~\citep{xu2025qwen25omni}, and \texttt{Qwen3-Omni-30B-A3B-Instruct}~\citep{xu2025qwen3omni} across 12 unseen test sets spanning clean and noisy dictation plus embodied commands (Appendix Table~\ref{tab:app_audio10}).

\paragraph{Clean Dictation Does Not Transfer to Real-Time Robot Control.}
Table~\ref{tab:audio_main} shows a sharp gap between transcription benchmarks and embodied control. Dedicated dictation and general omni-modal models lead clean WER and CER, but break down on noisy spoken commands: \texttt{Qwen2.5-Omni-7B} fails nearly all English robot commands, while \texttt{Qwen3-Omni-30B-A3B} runs at only 12.1~Hz and misses most 10~dB English commands at 23.7\%. Wiring external ASR onto the base Fast-RUA backbones fails severely on mid-motion English commands (0.8\%--31.4\%) and drops to 46.9\% on noisy Xiangqi. Even when paired with our own adapted text backbones, external ASR adds 36--74~ms latency, hallucinates on 32--50 of 100 pure noise clips, and degrades sharply under 10~dB noise.

In contrast, \uniduplex-27B reaches \textbf{99.85\%} on 10~dB English commands (+13.7 to +27.5~pp over 27B ASR pipelines) and \textbf{100\%} Xiangqi recall with zero false stops, while maintaining 3.8\%--4.3\% Mandarin CER across clean and noisy speech. Single-GPU \uniduplex-9B fits in 20.2~GB, smaller than \texttt{Qwen3-ASR} $\to$ 9B, and beats both 27B ASR pipelines on noisy English with 0/100 noise false stops.

\paragraph{Bridge Design, Zero Visual Drift, and Fast Wakeup.}
Comparing five audio-to-LLM bridge designs on identical 27B hardware (Appendix Table~\ref{tab:app_bridge5}), a naive MLP projector fails to follow spoken commands at 28.2\% and passing discrete \texttt{argmax} CTC text degrades under 5~dB noise, whereas combining soft word embeddings with acoustic residuals recovers reliable command understanding at \textbf{97.5\%}. With token-gated \texttt{AudioExpertLoRA} (Eq.~\eqref{eq:gated_lora}), we observe zero logit drift on the non-audio inputs tested. In zero-shot evaluation across 42 unseen dual-arm RoboDojo tasks~\citep{chen2026robodojo}, the visual monitor raises no false alarms (\textbf{0/1,050}). Meanwhile, the 2-layer wakeup gate filters non-speech in \textbf{8.4--8.5~ms}, $4.3$--$8.2\times$ faster than external ASR, with 0/100 noise wakeups and 100\% speech recall (Appendix Table~\ref{tab:app_hyst_wakeup}).

\subsection{RMS Mechanism and Downward Early-Exit Pareto}
\label{sec:exp_depth}

\begin{figure*}[t]
\centering
\includegraphics[width=\textwidth]{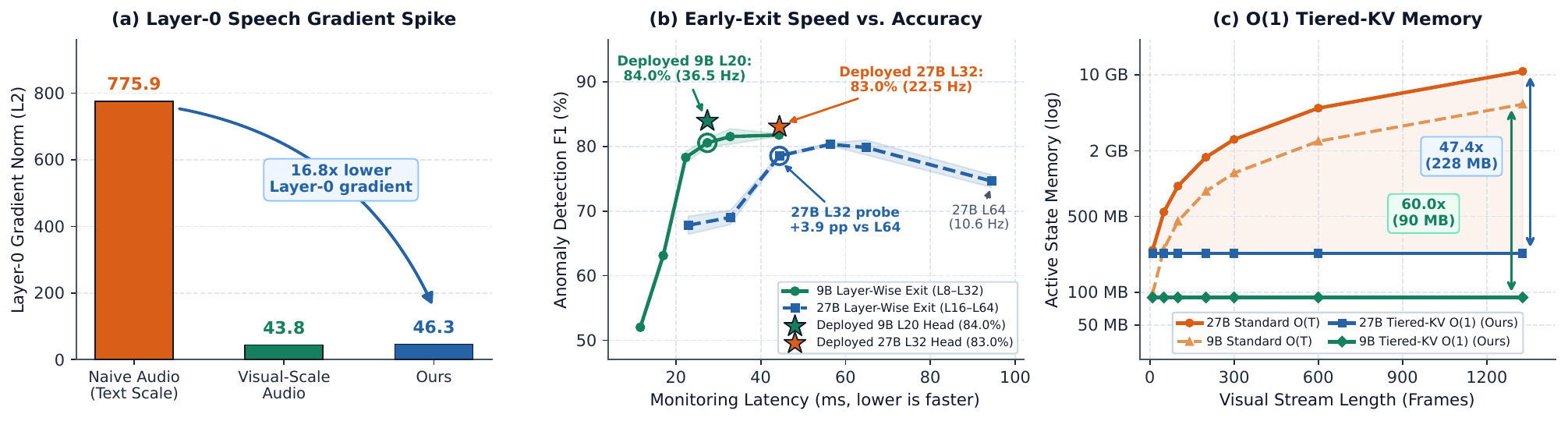}
\caption{\textbf{Speech Gradient Alignment, Early-Exit Speed-Accuracy Tradeoff, and $O(1)$ Memory.} (a)~\texttt{CTCAudioBridge} cuts the Layer-0 speech gradient spike $16.8\times$ compared with naive text-scale audio projection. (b)~Exiting at mid-depth ($L_{20}$ on 9B, $L_{32}$ on 27B) matches or beats full-depth anomaly detection at roughly $2\times$ speed for both layer-wise classifiers (curves, 3 seeds) and our deployed exit heads ($\star$: 84.0\% on 9B $L_{20}$, 83.0\% on 27B $L_{32}$). (c)~Tiered-KV keeps active memory flat across 10--1,328 frames, saving $47.4\times$ on 27B and $60.0\times$ on 9B.}
\label{fig:results_panel}
\end{figure*}

\paragraph{Vocabulary Anchoring Eliminates a $17.7\times$ Gradient Spike.}
Figure~\ref{fig:results_panel}(a) confirms our scale diagnosis across all 64 layers of Qwen3.5-27B. Because text embeddings are $50.9\times$ smaller in RMS norm than visual tokens, projecting raw audio down to that tiny text scale amplifies Layer-0 gradients $17.7\times$ via \texttt{RMSNorm}'s inverse-norm scaling (Eq.~\eqref{eq:rmsnorm_jac}) and distorts activations through Layer~64. Matching visual scale alone removes the gradient spike (43.8) but cannot align speech to words without CTC supervision (28.2\% command accuracy), whereas \texttt{CTCAudioBridge} both cuts Layer-0 gradients $16.8\times$ (46.3) and keeps Layer-64 activations within 0.3\% of native text.

\paragraph{Mid-Depth Monitoring Beats Full Depth at Roughly $2\times$ Speed.}
Training layer-wise anomaly classifiers across 3 seeds on 1,200 streaming validation frames (Figure~\ref{fig:results_panel}(b), Appendix Table~\ref{tab:app_depth3seed}), mid-depth features prove better suited to anomaly detection than final-layer generation features. On 9B, exiting at $L_{20}/32$ matches full-depth anomaly detection at 98.5\% relative accuracy and $1.6\times$ speed (36.5~Hz). On 27B, exiting at $L_{32}/64$ or $L_{40}/64$ \textbf{outperforms full $L_{64}$ (74.6\% F1) by +3.9 to +5.7~pp at $1.7$--$2.1\times$ speed}. With end-to-end training, our deployed exit heads raise F1 to \textbf{83.0\%--84.0\%} while keeping false alarms under 0.7\% across the 1,076 routine motion frames (Figure~\ref{fig:results_panel}(b)).

On the validation monitoring split (Appendix \mbox{Table~\ref{tab:app_vdelta}}), Spatial Top-8 visual deltas suppress false alarms caused by the robot's own arm motion once trained end-to-end with the exit head, cutting 27B static false alarms $8.4\times$, lifting visual-only anomaly recall from 52\% to 60\% at the same false-alarm rate, and keeping zero-shot RoboDojo false alarms at 0/1,050 versus 33/1,050 without deltas. On RoboDojo (Appendix \mbox{Table~\ref{tab:app_hyst_wakeup}}), requiring two consecutive detections for vision eliminates single-frame visual false stops (0/1,050), whereas triggering immediately on one speech chunk is essential: because short stop commands fit inside one 0.5~s chunk, requiring two consecutive speech chunks adds a 500~ms delay and drops urgent speech recall by 50 to 62~pp.

\subsection{Streaming Memory, Concurrent Speed, and Upward Depth}
\label{sec:exp_func}

\begin{table}[!tb]
\centering
\caption{\textbf{Backfill, Tiered-KV, and Rollback.} Recall requires both object and destination keywords. False confirmation measures how often the model claims it said an unspoken word. Backfill times exclude background work.}
\label{tab:func_ablation}
\vskip 0.02in
\resizebox{\columnwidth}{!}{%
\begin{tabular}{llcc}
\toprule
\textbf{Ablation} & \textbf{Condition} & \textbf{\uniduplex-9B} & \textbf{\uniduplex-27B} \\
\midrule
\multirow{3}{*}{\shortstack[l]{Lazy KV Backfill\\8K Recall $\uparrow$}} & Query Only (No Prefix) & 0.0\% & 0.0\% \\
 & Full Recompute on Trigger & 100.0\% (191.1~ms) & 100.0\% (556.2~ms) \\
 & \textbf{Lazy KV Backfill (Ours)} & \textbf{100.0\% (50.2~ms, 3.8$\times$)} & \textbf{100.0\% (96.8~ms, 5.8$\times$)} \\
\midrule
\multirow{3}{*}{\shortstack[l]{Tiered-KV Memory\\300-Step Recall $\uparrow$ ($N{=}64$)}} & Recent Context Only & 0.0\% & 0.0\% \\
 & Full History & 100.0\% (1,785~ms) & 100.0\% (3,070~ms) \\
 & \textbf{Tiered-KV $O(1)$ (Ours)} & \textbf{100.0\% (589~ms, 3.0$\times$)} & \textbf{100.0\% (1,533~ms, 2.0$\times$)} \\
\midrule
\multirow{2}{*}{\shortstack[l]{Barge-In Rollback\\False Confirmation $\downarrow$ ($N{=}64$)}} & Full Reply & 87.5\% & 100.0\% \\
 & \textbf{Spoken Prefix + Marker} & \textbf{0.0\%} & \textbf{0.0\%} \\
\bottomrule
\end{tabular}%
}
\end{table}

\paragraph{Prefix Reuse and Streaming Memory.}
Across tested prefix lengths, backfill and full recomputation both achieve \textbf{100.0\%} recall, versus 0.0\% for the query alone (Table~\ref{tab:func_ablation}, Appendix Table~\ref{tab:app_backfill_scale}). At 8K tokens, backfill speeds up foreground inference by \textbf{3.8$\times$} on 9B and \textbf{5.8$\times$} on 27B. The median per-query mean absolute logit difference stays below 0.04 in BF16. In a separate 4K test, median waits stay at most 0.05~ms at 5\% retention and reach 83.7~ms at 100\%.

We simulate 300 steps with text placeholders. The last 20 alone give 0.0\% recall. Adding the initial instruction matches full-history recall (100.0\%) with $2.0$--$3.0\times$ faster generation. At 1,328 frames, $W=8$ reduces KV and DeltaNet storage by $47.4\times$ on 27B and $60.0\times$ on 9B (Figure~\ref{fig:results_panel}(c), Appendix Table~\ref{tab:app_kv}).

In 64 paired trials per model (eight templates), we ask whether the assistant said a keyword from the unspoken second clause. With both clauses in the history, false confirmation rates are 87.5\% on 9B and 100.0\% on 27B. Replacing the second clause with \texttt{<interrupted/>} reduces both to \textbf{0.0\%}.

\paragraph{Concurrent Speed and Upward-Depth Audit.}
Having verified each mechanism individually, we measure end-to-end interrupt latency when Fast Exit vision, streaming audio, and background backfill run concurrently on one B200 GPU (Appendix Table~\ref{tab:app_timeline}). \uniduplex-9B responds from audio arrival to the first replanning token in \textbf{92.9~ms} median latency while monitoring at 39.0~Hz (0.01~ms backfill wait), and \uniduplex-27B responds in \textbf{166.4~ms} at 24.2~Hz.

We also test whether extra depth improves planning~\citep{geiping2025latent,saunshi2025looped} on 96 unseen manipulation coding tasks by passing hidden states through upper attention layers $K\in\{1,2,3\}$ times, where $K=1$ is a standard single pass and $K=2,3$ reuse those layers (implementation details in Appendix Table~\ref{tab:app_loop_ablation}). Explicit \texttt{<think>} reasoning takes 72.2~s per task and gives 14.6\% valid Python programs. Distilled looping improves validity by at most 2.1~pp at $K=2$ (paired $p\geq0.50$) and drops at $K=3$. The extra passes increase latency without consistent monitoring gains (Appendix Table~\ref{tab:app_depth3seed}), so \emph{Deep Pass} keeps single-pass $K=1$.

\subsection{Single-GPU Precision and Closed-Loop Simulation}
\label{sec:exp_pareto}

\begin{table}[!tb]
\centering
\caption{\textbf{Single-GPU Precision Audit ($N=96$ Unseen Coding Tasks).} Backbone-only VRAM ($T=0.6$, 2,048-token cap). Four-bit W4-NF4 lifts valid Python syntax by breaking BF16 repetition loops, but drops roughly one-third of motion commands and lowers target-object match against BF16.}
\label{tab:precision_audit}
\vskip 0.02in
\resizebox{\columnwidth}{!}{%
\begin{tabular}{lccccc}
\toprule
\textbf{Model \& Precision} & \textbf{VRAM (GB)} & \textbf{Exit (Hz)} & \textbf{Valid Code} & \textbf{Motion Calls} & \textbf{Obj.\ vs.\ BF16} \\
\midrule
9B BF16 (Native) & 17.63 & 34.5 & 82.3\% & \textbf{10.72} & -- \\
9B W4-NF4 (g64) & 7.96 & 30.2 & 96.9\% & 7.03 & 35.5\% \\
27B BF16 (Native) & 51.06 & 21.4 & 90.6\% & \textbf{9.00} & -- \\
27B W4-NF4 (g64) & 17.28 & 21.6 & 99.0\% & 6.21 & 41.9\% \\
\bottomrule
\end{tabular}%
}
\end{table}

\begin{figure*}[t]
\centering
\includegraphics[width=0.85\textwidth]{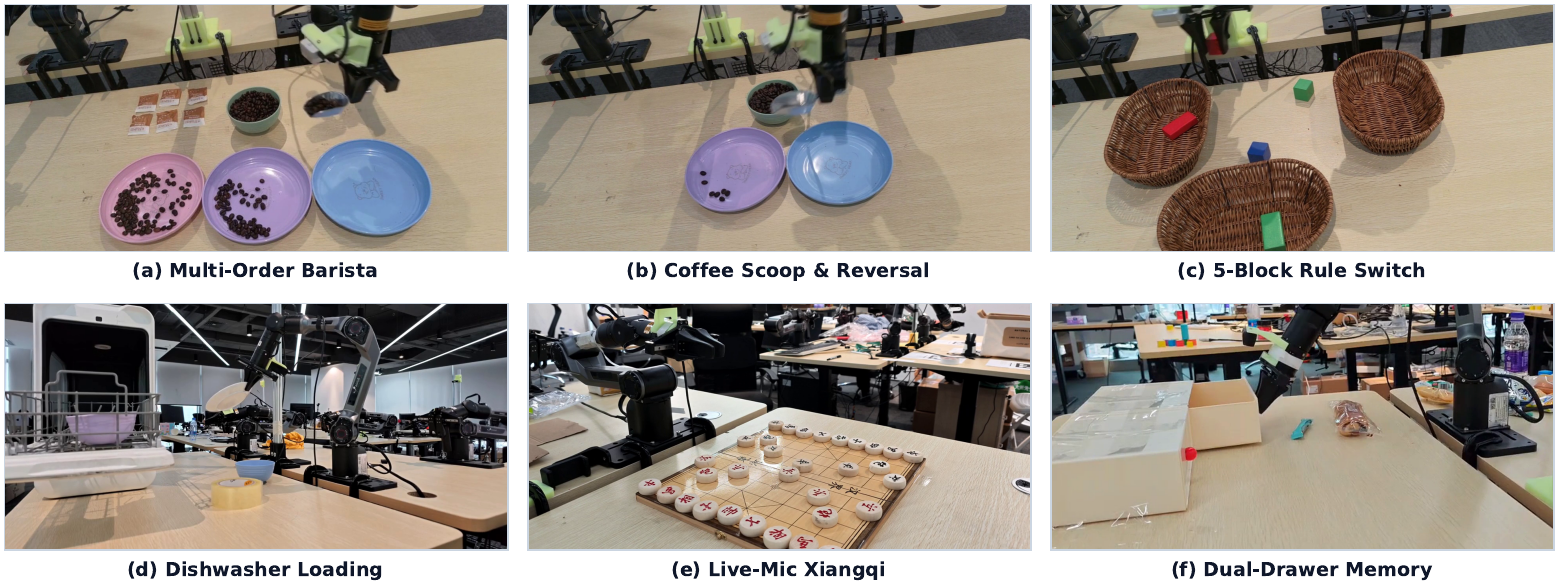}
\vskip 0.03in
\caption{\textbf{Six Live Full-Duplex Tabletop Tasks on One RTX~5090.} Single-GPU \uniduplex-9B sustains 1.0$\times$ real-time control with 57--85~ms arm-halt commands, zero visual false alarms, and 86.7\%--100.0\% success across tasks (a)--(f).}
\label{fig:real_robot_6}
\end{figure*}

\paragraph{Fitting 9B and 27B onto One 32~GB GPU.}
Before running closed-loop control on a single 32~GB RTX~5090, we must fit the model into GPU memory: \uniduplex-9B fits natively in BF16 (17.6~GB backbone), whereas \uniduplex-27B requires 51.1~GB in BF16 and needs quantization. Table~\ref{tab:precision_audit} compares native BF16 against 4-bit W4-NF4~\citep{dettmers2023qlora} on 96 unseen robot coding tasks (Appendix Table~\ref{tab:app_pack4_audit}). At first glance, 4-bit quantization looks better because it breaks BF16 repetition loops and raises valid Python code to 96.9\%--99.0\%.

However, inspecting the generated programs shows two hidden control failures: 4-bit weights skip roughly one-third of motion commands (7.0 vs.\ 10.7 calls on 9B) and match BF16 target-object IDs on only 35.5\%--41.9\% of tasks, while compressing 27B Layer-32 exit confidence from 0.999 down to 0.32. Keeping the first 32 monitoring layers in 8-bit via mixed-precision \textbf{W8($L_{0\dots 31}$)+W4-NF4($L_{32\dots 63}$)} fits 27B in 23.4~GB and restores full BF16 exit confidence. We therefore deploy native \textbf{9B BF16} for full trajectory precision and \textbf{27B W8/W4} when running the 27B model on one 32~GB GPU.

\paragraph{Closed-Loop Simulation on LIBERO-Live and RUABench.}
We evaluate continuous-time closed-loop control on two dynamic manipulation benchmarks. First, across all 8 unseen LIBERO-Live tasks over 3 seeds (264 episodes, Appendix Table~\ref{tab:app_libero})~\citep{liu2023libero,zhu2026liverua}, raising visual monitoring from 2~Hz to 20~Hz lifts \uniduplex-9B sudden-shift detection recall by \textbf{+18.6~pp} (71.4\% to 90.0\%, while end-to-end sudden-shift SR remains constrained by 9B manipulation at 8.3\% vs.\ 12.5\%) and keeps spoken-interruption recall at 100\%. Single-GPU 27B W8/W4 cuts 20~Hz false alarms $3.3\times$ and matches the 2-GPU BF16 LiveRUA-27B baseline on sudden-shift task success (\textbf{41.7\%}), while trailing the 2-GPU upper bound on static and goal-switch tasks due to the 4-bit upper-layer motion loss noted above.

Second, on 17 dynamic tasks from RUABench \texttt{Dyn-17} over 3 seeds (51 episodes per condition, Appendix Table~\ref{tab:app_ruabench}), end-to-end task completion remains 0.0\% for every tested system including cloud \texttt{GPT-6.3}, so progress score isolates continuous-time responsiveness. Across 3 seeds, switching \uniduplex-9B from 2~Hz full-depth monitoring to 10~Hz Fast Exit ($L_{20}$, 68.6~ms) raises score from 3.84 to \textbf{5.84} with \textbf{0/14,479} false stops. In the seed-0 $2\times 2$ ablation (Appendix Table~\ref{tab:app_ruabench_cliff}), pushing full-depth $L_{32}$ to 10~Hz takes 125.3~ms per frame, exceeding the 100~ms inter-frame budget and dropping score from 4.47 to 2.06, whereas $L_{20}$ stays under budget and climbs from 3.18 to \textbf{5.88}.

\subsection{Live Real-Robot Validation on One RTX~5090}
\label{sec:exp_real}

\begin{table}[!tb]
\centering
\caption{\textbf{Live Real-Robot Results Across Six Tasks.} Left: representative 1.0$\times$ rollout on RTX~5090 (Halt Cmd: chunk readiness to halt command, excluding capture and braking). Right: separate 30-trial SR.}
\label{tab:real_robot}
\vskip 0.02in
\resizebox{\columnwidth}{!}{%
\begin{tabular}{lcccc|c}
\toprule
 & \multicolumn{4}{c|}{\textbf{Logged 1.0$\times$ Rollout Telemetry}} & \textbf{30-Trial} \\
\textbf{Live Piper Task (1$\times$ RTX~5090)} & \textbf{Dur.} & \textbf{Halt Cmd} & \textbf{Replan} & \textbf{Vis.\ FP} & \textbf{SR} \\
\midrule
(a) Multi-Order Barista & 81.4~s & 64.5~ms & 0.31~s & 0/1,183 & 90.0\% (27/30) \\
(b) Coffee Scoop \& Reversal & 49.2~s & 57--73~ms & 0.56--0.65~s & 0/376 & 93.3\% (28/30) \\
(c) 5-Block Rule Switch & 53.9~s & 72.0~ms & 0.44~s & 0/195 & 86.7\% (26/30) \\
(d) Dishwasher Loading & 49.4~s & 84.8~ms & 0.77~s & 0/858 & 96.7\% (29/30) \\
(e) Live-Mic Xiangqi & 43.4~s & 72.3~ms & 0.40--0.48~s & 0/652 & 90.0\% (27/30) \\
(f) Dual-Drawer Memory & 100.2~s & 73.4~ms & 1.07~s & 0/149 & 100.0\% (30/30) \\
\bottomrule
\end{tabular}%
}
\end{table}

Finally, we validate \uniduplex-9B BF16 on a physical Piper robotic arm running entirely on one RTX~5090 with no external speech recognizer across six continuous tabletop tasks (Figure~\ref{fig:real_robot_6} and Table~\ref{tab:real_robot}). Across logged 1.0$\times$ rollouts, the single model monitors at 27--35~Hz, issues an arm-halt command within \textbf{57--85~ms} of audio-chunk arrival, replans control code in \textbf{0.31--1.07~s}, and triggers zero false visual stops (up to 1,183 frames per run). Across separate 30-trial evaluations, it reaches \textbf{86.7\%--100.0\%} success (167/180 total). Replanning over an unbounded 17K-token history stalled in perception loops, whereas keeping context compact via Tiered-KV ($\sim$500--700 tokens) sustained 1.0$\times$ execution (short-prefix backfill alone gives 1.05--1.12$\times$ foreground speedup; Appendix Table~\ref{tab:app_backfill_scale}).

\section{Limitations and Conclusion}
\label{sec:conclusion}

\paragraph{Limitations.}
First, we leave speech synthesis as a separate downstream module. Dedicated transcription models (\texttt{Qwen3-Omni-30B-A3B} and \texttt{Qwen3-ASR-1.7B}) still lead clean dictation accuracy, and 9B still triggers false stops on 6.25\% of casual Xiangqi chat during full-depth generation despite zero early-exit false alarms. Second, single-GPU unified 20~Hz execution on LIBERO-Live \texttt{Unseen-8} still trails 2-GPU BF16 dual-model SR on static and goal-switch tasks, while RUABench \texttt{Dyn-17} task SR remains 0.0\% across all evaluated models. Third, recurrent depth under online RL and high-velocity contact benchmarks remain future work.

\paragraph{Conclusion.}
We show that one unified model with consistent streaming memory can support continuous-time omni-modal robot control on a single GPU. \uniduplex\ combines zero-regression native speech bridging, mid-depth Fast Exit with Lazy KV Backfill, and $O(1)$ Tiered-KV memory with Barge-In Rollback inside one hybrid backbone. \uniduplex-27B beats external ASR and omni-modal baselines on noisy English commands by +13.7 to +76.2~pp with 100.0\% Xiangqi recall, zero false stops, $4.3$--$8.2\times$ faster wakeup gating, and zero visual drift. Lazy KV Backfill speeds up 8K-token foreground prefill $3.8$--$5.8\times$ on B200 with 93--166~ms concurrent interrupt-to-first-token latency, and Tiered-KV sustains 1.0$\times$ real-time control across closed-loop simulation and six live tabletop tasks on one RTX~5090 (167/180 trials).

\newpage
\section*{Impact Statement}\label{sec:impact}
This paper presents architectural mechanisms and empirical findings for running a single multimodal foundation model in continuous, interruptible full-duplex time on one GPU. Faster spoken barge-in, zero-regression visual grounding, and bounded working memory improve responsiveness and safety in interactive human-robot workspaces. Conversely, missed visual anomalies or delayed spoken stops under out-of-distribution motion or severe acoustic noise can still lead to dropped objects, unintended contact, or spills. As with any autonomous physical control system, real-world deployment therefore requires hardware velocity, force, and workspace safety guardrails alongside independent physical emergency stops.

\bibliography{references}
\bibliographystyle{icml2027}

\newpage
\appendix
\onecolumn
\section{Additional Experimental Results and Breakdowns}
\label{app:details}

\paragraph{Checkpoint Lineage and Bit-Exact Equivalence.}
All \uniduplex\ audio models (our 270~h baseline and our released bilingual-scaled \uniduplex-9B and \uniduplex-27B models) share the exact same frozen vision-language backbone and frozen Spatial Top-8 Fast Exit visual heads (\texttt{visual\_head\_max\_abs\_diff = 0.0}), differing solely in the compact audio adapter, bridge, and top-8 audio-encoder weights (737.6~MB on 9B with 47.19M rank-64 LoRA and 140.87M bridge; 1,044.7~MB on 27B with 123.73M rank-64 LoRA and 144.02M bridge). For inputs containing only visual and text tokens, $m=0$ in Eq.~\eqref{eq:gated_lora}, so \texttt{AudioExpertLoRA} leaves the frozen projections unchanged. We measured \texttt{max\_abs\_diff = 0.0} in the text-only test. For each backbone size, the non-audio evaluations (Tables~\ref{tab:func_ablation}, \ref{tab:app_backfill_scale}, \ref{tab:app_depth3seed}, \ref{tab:app_libero}, \ref{tab:app_vdelta}) produce identical outputs across audio checkpoints. All unified audio benchmarks, concurrent B200 timelines, micro-benchmarks, trigger-confirmation and wakeup ablations, and RoboDojo-42 runs execute on the released bilingual-scaled models.

\subsection{Complete Bilingual Audio Suite, Scoring Protocol, and Bridge Dissection}
\label{sec:app_audio_details}
Table~\ref{tab:app_audio10} reports all 9 held-out ASR columns (including WenetSpeech \texttt{TEST\_NET} and \texttt{TEST\_MEETING}~\citep{zhang2022wenetspeech}, $N=256$ per split and $N=80$ at 5~dB) plus all 6 embodied robot and Xiangqi splits across our Oracle human-transcript control (\texttt{Oracle Text} $\to$ 27B), \texttt{Whisper-large-v3-turbo} $\to$ 9B/27B, native \texttt{Qwen3-ASR-1.7B}~\citep{shi2026qwen3asr} $\to$ 9B/27B (evaluated under its official \texttt{transformers==4.57.6} runtime), end-of-utterance \texttt{Qwen2.5-Omni-7B} and \texttt{Qwen3-Omni-30B-A3B-Instruct}~\citep{xu2025qwen3omni}, and our released \uniduplex-9B and \uniduplex-27B models. Table~\ref{tab:app_v4_scale} traces the architecture and bilingual data scaling progression from our 270~h baseline to full scaling, and Table~\ref{tab:app_bridge5} details the controlled 5-way audio bridge ablation on identical 27B + 648M hardware ($N=26$ unseen spoken robot command clips). \textbf{EN Robot F1 Scoring and Cascade Parity.} For each urgent English command turn $i \in \{1,\dots,44\}$, we strip XML/control tags and generic boilerplate stopwords from the reference reply and model output to obtain content-word sets $G_i$ and $P_i$, compute per-turn content-word F1 as $2|G_i \cap P_i|/(|G_i|+|P_i|)$, and average across all 44 turns (for example, 43 exact turns plus one 14/15-word match averages to 99.85\%). All external ASR pipelines (\texttt{Fast-RUA-9B/27B} and \texttt{Ours-9B/27B (text)}) share the identical evaluation harness, ASR transcripts, image inputs, prompt format, greedy decoding, and scorer, differing solely in VLM weights: \texttt{Fast-RUA} lacks full-duplex reply formatting, whereas \texttt{Ours (text)} uses the exact non-audio weights of \uniduplex\ ($m=0$). \texttt{Oracle Text} is left blank on EN Robot because \texttt{val\_audio\_mon.json} stores raw WAV audio and target replies without human text transcripts.

\begin{table}[t!]
\centering
\caption{Complete bilingual audio comparison across 9 ASR columns (WER/CER $\downarrow$), EN/ZH mid-motion robot commands, and Xiangqi commands ($\tau=0.50$), with zero missing baseline splits. Bold marks the single best system per column.}
\label{tab:app_audio10}
\vskip 0.04in
\resizebox{\textwidth}{!}{%
\begin{tabular}{lcccccccccccc}
\toprule
\textbf{System} & \textbf{EN Cln} & \textbf{EN 10\,dB} & \textbf{EN Oth} & \textbf{EN 5\,dB} & \textbf{ZH Cln} & \textbf{ZH 10\,dB} & \textbf{ZH 5\,dB} & \textbf{Wenet Net} & \textbf{Wenet Meet} & \textbf{EN Rob Cln/10\,dB} & \textbf{ZH Rob Cln/10\,dB} & \textbf{ZH XQ Cln/10\,dB} \\
\midrule
\texttt{Oracle Text} $\to$ 27B & 0.00\% & 0.00\% & 0.00\% & 0.00\% & 0.00\% & 0.00\% & 0.00\% & 0.00\% & 0.00\% & -- & 100/0\% \;|\; 100/0\% & 75.0/0\% \;|\; 75.0/0\% \\
\midrule
\texttt{Whisper-turbo} $\to$ Fast-RUA-9B & 6.34\% & 7.29\% & 10.87\% & 6.22\% & 8.79\% & 11.04\% & 18.58\% & 11.40\% & 19.04\% & 6.35 / 1.90\% & 0.0/0\% \;|\; 0.0/0\% & 0.0/0\% \;|\; 3.1/0\% \\
\texttt{Whisper-turbo} $\to$ Fast-RUA-27B & 6.34\% & 7.29\% & 10.87\% & 6.22\% & 8.79\% & 11.04\% & 18.58\% & 11.40\% & 19.04\% & 31.43 / 27.50\% & 100/0\% \;|\; 95.0/0\% & 78.1/0\% \;|\; 78.1/0\% \\
\texttt{Qwen3-ASR-1.7B} $\to$ Fast-RUA-9B & 5.47\% & 5.86\% & 9.00\% & 5.18\% & 1.19\% & 1.27\% & 1.10\% & \textbf{3.89\%} & \textbf{5.17\%} & 0.83 / 2.05\% & 0.0/0\% \;|\; 0.0/0\% & 0.0/0\% \;|\; 0.0/0\% \\
\texttt{Qwen3-ASR-1.7B} $\to$ Fast-RUA-27B & 5.47\% & 5.86\% & 9.00\% & 5.18\% & 1.19\% & 1.27\% & 1.10\% & \textbf{3.89\%} & \textbf{5.17\%} & 26.12 / 16.31\% & 100/0\% \;|\; 75.0/0\% & 87.5/0\% \;|\; 46.9/0\% \\
\midrule
\texttt{Whisper-turbo} $\to$ Ours-9B (text) & 6.34\% & 7.29\% & 10.87\% & 6.22\% & 8.79\% & 11.04\% & 18.58\% & 11.40\% & 19.04\% & 87.61 / 72.31\% & 90.0/0\% \;|\; 80.0/0\% & 78.1/0\% \;|\; 87.5/0\% \\
\texttt{Whisper-turbo} $\to$ Ours-27B (text) & 6.34\% & 7.29\% & 10.87\% & 6.22\% & 8.79\% & 11.04\% & 18.58\% & 11.40\% & 19.04\% & 88.73 / 72.40\% & 95.0/0\% \;|\; 90.0/0\% & 81.3/0\% \;|\; 81.3/0\% \\
\texttt{Qwen3-ASR-1.7B} $\to$ Ours-9B (text) & 5.47\% & 5.86\% & 9.00\% & 5.18\% & 1.19\% & 1.27\% & 1.10\% & \textbf{3.89\%} & \textbf{5.17\%} & 87.34 / 89.93\% & 90.0/0\% \;|\; 90.0/0\% & 90.6/0\% \;|\; 90.6/0\% \\
\texttt{Qwen3-ASR-1.7B} $\to$ Ours-27B (text) & 5.47\% & 5.86\% & 9.00\% & 5.18\% & 1.19\% & 1.27\% & 1.10\% & \textbf{3.89\%} & \textbf{5.17\%} & 80.73 / 86.13\% & 95.0/0\% \;|\; 91.3/0\% & 96.1/0\% \;|\; 93.8/0\% \\
\texttt{Qwen2.5-Omni-7B} & 6.13\% & 6.17\% & 5.46\% & 6.59\% & 0.78\% & 1.33\% & 2.30\% & 5.38\% & 8.38\% & 0.00 / 0.00\% & 0.0/0\% \;|\; 5.0/0\% & 0.0/0\% \;|\; 3.1/0\% \\
\texttt{Qwen3-Omni-30B-A3B} & \textbf{3.37\%} & \textbf{3.65\%} & \textbf{4.71\%} & \textbf{4.89\%} & \textbf{0.61\%} & \textbf{0.61\%} & \textbf{0.37\%} & 4.52\% & 5.65\% & 26.13 / 23.66\% & 95.0/0\% \;|\; \textbf{100/0\%} & 87.5/0\% \;|\; 84.4/0\% \\
\midrule
\uniduplex-9B & 7.74\% & 9.04\% & 12.29\% & 9.18\% & 3.82\% & 3.88\% & 3.96\% & 7.37\% & 12.67\% & 98.21 / 97.18\% & 95.0/0\% \;|\; 85.0/0\% & 100/0\%$^\dagger$ \;|\; 100/0\%$^\dagger$ \\
\textbf{\uniduplex-27B (Primary)} & 6.88\% & 8.17\% & 11.82\% & 7.77\% & 4.20\% & 4.28\% & 5.06\% & 8.09\% & 14.23\% & \textbf{99.55 / 99.85\%} & 95.0/0\% \;|\; 95.0/0\% & \textbf{100/0\%} \;|\; \textbf{100/0\%} \\
\bottomrule
\end{tabular}%
}
\vspace{1pt}
{\footnotesize $^\dagger$On \uniduplex-9B, Xiangqi early-exit FPR is 0.0\% and generative chat FPR is 6.25\% (1/16); \uniduplex-27B achieves 0.0\% on both early-exit and generative FPR. \texttt{Qwen3-Omni-30B-A3B} requires 59.10~GB BF16 VRAM (Thinker-only) and runs vision+audio at 12.14~Hz (82.36~ms).}
\end{table}

\begin{table}[t!]
\centering
\caption{Controlled 5-way audio bridge ablation on the same 27B backbone and frozen audio encoder across English/Mandarin speech (WER/CER $\downarrow$) and unseen mid-motion robot commands ($N=26$).}
\label{tab:app_bridge5}
\vskip 0.04in
\resizebox{\textwidth}{!}{%
\begin{tabular}{lcccccccc}
\toprule
\textbf{Audio Architecture (Identical 27B + 648M Encoder)} & \textbf{EN Clean} & \textbf{EN Other} & \textbf{ZH Clean} & \textbf{EN 10\,dB} & \textbf{EN 5\,dB} & \textbf{ZH 10\,dB} & \textbf{ZH 5\,dB} & \textbf{Robot F1 ($N=26$)} \\
\midrule
1. Naive Continuous Projector (No CTC) & $\sim$100\% & $\sim$100\% & $\sim$100\% & -- & -- & -- & -- & 28.20\% \\
2. Pure CTC Greedy Decode (0 LLM) & 20.68\% & 23.27\% & 20.84\% & 23.49\% & 30.03\% & 25.18\% & 31.81\% & -- \\
3. Discrete CTC-Text Pipeline (\texttt{argmax} $\to$ 27B) & 17.79\% & 19.08\% & 19.76\% & 20.51\% & 26.54\% & 25.99\% & 32.97\% & 67.57\% \\
4. \texttt{CTCAudioBridge} Soft-Lexical Only ($\mathbf{r}_{\text{ac}}=0$) & 14.53\% & 16.44\% & \textbf{15.87\%} & 17.90\% & 24.19\% & 20.70\% & 27.87\% & 84.31\% (+16.74\,pp) \\
5. \textbf{Full \texttt{CTCAudioBridge} (SoftLex + Acoustic Res.)} & \textbf{14.41\%} & \textbf{15.95\%} & 16.54\% & \textbf{17.21\%} & \textbf{22.22\%} & \textbf{19.98\%} & \textbf{26.97\%} & \textbf{97.53\% (+29.96\,pp)} \\
\bottomrule
\end{tabular}%
}
\end{table}

\begin{table}[t!]
\centering
\caption{Bilingual speech scaling and architecture progression (270~h frozen audio encoder, $r{=}32$, hard argmax $\to$ scaled top-8 audio encoder, $r{=}64$, soft non-blank $\tau_{\text{keep}}{=}0.15$ with WenetSpeech, MUSAN, RIR, and 12.5\% embodied replay). Every checkpoint preserves zero non-audio drift and \texttt{0/100} noise FPR.}
\label{tab:app_v4_scale}
\vskip 0.04in
\resizebox{\textwidth}{!}{%
\begin{tabular}{llcccccccc}
\toprule
\textbf{Model Stage} & \textbf{Audio Data / Config} & \textbf{EN Cln} & \textbf{EN Oth} & \textbf{ZH Cln} & \textbf{ZH 10\,dB} & \textbf{Wenet Net/Meet} & \textbf{EN Rob Cln/10\,dB} & \textbf{ZH XQ Cln/10\,dB} & \textbf{Vis.\ Drift} \\
\midrule
9B Baseline & $\sim$270\,h, frozen AT, $r{=}32$ & 11.25\% & 15.77\% & 22.31\% & 21.25\% & -- & 84.95\% / 84.58\% & 75.0 / 62.5\% & 0.0 \\
9B Scaled (Mid) & 2,079\,h, top-8 AT, $r{=}64$, $\tau{=}0.15$ & 7.85\% & 12.56\% & 3.90\% & 4.93\% & 12.44 / 12.96\% & 97.07\% / 99.24\% & 96.88 / 100.0\% & 0.0 \\
\textbf{9B Scaled (Released)} & \textbf{4,155\,h cum., top-8 AT, $r{=}64$} & 7.74\% & 12.29\% & \textbf{3.82\%} & \textbf{3.88\%} & \textbf{7.37 / 12.67\%} & 98.21\% / 97.18\% & \textbf{100.0 / 100.0\%} & \textbf{0.0} \\
\midrule
27B Baseline & $\sim$270\,h, frozen AT, $r{=}32$ & 8.26\% & 12.10\% & 15.59\% & 13.89\% & -- & 93.18\% / 94.16\% & 100.0 / 84.38\% & 0.0 \\
27B Stage~A & 362\,h (Libri+AISHELL), top-8 AT & 7.63\% & 14.47\% & \textbf{2.22\%} & \textbf{2.36\%} & -- & 100.0\%$^*$ / 100.0\%$^*$ & 100.0 / 96.88\% & 0.0 \\
\textbf{27B Scaled (Primary)} & \textbf{2,078\,h multi-domain, top-8 AT, $r{=}64$} & \textbf{6.88\%} & \textbf{11.82\%} & 4.20\% & 4.28\% & 8.09 / 14.23\% & \textbf{99.55\% / 99.85\%} & \textbf{100.0 / 100.0\%} & \textbf{0.0} \\
\bottomrule
\end{tabular}%
}
\vspace{1pt}
{\footnotesize $^*$Stage~A EN Robot evaluated on the 26-turn internal subset; all baseline and scaled rows use the full 44-turn EN Robot evaluation suite. On \uniduplex-27B, both clean and 10\,dB Xiangqi achieve 0.0\% early-exit and 0.0\% generative chat FPR.}
\end{table}

\subsection{Concurrent Interrupt Timeline, Micro-Benchmarks, and Memory Accounting}
\label{sec:app_timeline}
On the live RTX~5090 dishwasher rollout (\texttt{act4\_bargein}), server logs record 7.91~ms 2-layer acoustic wakeup, 84.35~ms $L_{20}$ semantic halt-command issuance (from 0.5~s chunk arrival, excluding capture buffering and mechanical braking), 782.5~ms median Deep Pass replanning, and 35.9--36.7~ms (27.3--27.9~Hz) visual Fast Exit including ViT encoding. Table~\ref{tab:app_timeline} reports synchronized stage-by-stage latencies ($N=50$ trials, $T_{\text{ctx}}=1,280$) under concurrent Fast Exit vision, 0.5~s audio chunks, and background backfill on our released checkpoints with fused Gated DeltaNet kernels, where $t_0$ marks audio chunk availability immediately after 0.5~s capture. Table~\ref{tab:app_micro} lists isolated component micro-benchmarks on B200 (8 warmup and 30--100 synchronized trials).

For Table~\ref{tab:app_kv}, we measure PyTorch cache tensors at 1,280 tokens and scale only the attention KV component with prefix length. Figure~\ref{fig:results_panel}(c) includes KV and fixed DeltaNet states (147.75~MB on 27B and 49.5~MB on 9B). At 1,328 frames, $W=8$ reduces their combined footprint from 10.79~GB to 228~MB on 27B ($47.4\times$) and from 5.37~GB to 90~MB on 9B ($60.0\times$). We budget separately for one DeltaNet snapshot and a backfill buffer (10~MB on 27B and 8~MB on 9B for $W=8$, or 2~MB on 9B for $W=2$).

In the released robot example, the planner rebuilds its input from the initial goal, up to five recent events, and a fresh image. Audio turns use up to two recent frames. The live 9B stream uses 22.1~MB of KV for about 707 tokens including events, compared with 5.43~GB for full history ($246\times$). The controlled $W=2$ estimate uses 512 tokens (16.0~MB versus 5.32~GB, $332.5\times$).

The dialogue test in Section~\ref{sec:exp_func} uses a known interruption point. The optional session helper uses a fixed text cutoff. When the unspoken-token count is positive and the last assistant reply exceeds 18 characters, it keeps the first 18 and appends an ellipsis and \texttt{<interrupted/>}. Table~\ref{tab:app_micro} reports a separate cache rollback microbenchmark.

\begin{table}[t!]
\centering
\caption{Concurrent single-GPU interrupt timeline on B200 ($N=50$, $T_{\text{ctx}}=1,280$) for released checkpoints, with $t_0$ defined at audio chunk readiness.}
\label{tab:app_timeline}
\vskip 0.04in
\resizebox{0.98\textwidth}{!}{%
\begin{tabular}{lccccccc}
\toprule
\textbf{Model (BF16)} & \textbf{Wakeup Gate} & \textbf{Semantic EE} & \textbf{Sync Wait} & \textbf{Deep Pass TTFT} & \textbf{Total $t_0 \to t_4$} & \textbf{Vision Calm} & \textbf{Vision w/ Backfill} \\
 & \textbf{p50 / p95 (ms)} & \textbf{p50 / p95 (ms)} & \textbf{p50 / p95 (ms)} & \textbf{p50 / p95 (ms)} & \textbf{p50 / p95 (ms)} & \textbf{p50 (Hz)} & \textbf{p50 (Hz)} \\
\midrule
\textbf{\uniduplex-9B} & \textbf{9.41} / 11.14 & \textbf{32.42} / 60.77 & \textbf{0.01} / 0.02 & \textbf{51.33} / 61.68 & \textbf{92.92 / 130.71} & \textbf{33.0~Hz} & \textbf{39.0~Hz} (p95 30.5~ms) \\
\uniduplex-27B & 9.64 / \textbf{10.25} & 50.30 / 73.01 & 0.02 / 0.02 & 104.81 / 139.22 & 166.42 / 200.24 & 20.7~Hz & 24.2~Hz (p95 73.0~ms) \\
\bottomrule
\end{tabular}%
}
\end{table}

\begin{table}[t!]
\centering
\caption{Isolated component micro-benchmarks for released \uniduplex-9B and 27B checkpoints on B200 ($r{=}64, \alpha{=}128$, $\tau_{\text{keep}}{=}0.15$).}
\label{tab:app_micro}
\vskip 0.04in
\resizebox{0.88\textwidth}{!}{%
\begin{tabular}{lcc}
\toprule
\textbf{System Metric} & \textbf{\uniduplex-9B} & \textbf{\uniduplex-27B} \\
\midrule
Layers ($L_{\text{exit}}$ / Total) & 20 / 32 & 32 / 64 \\
Fast Exit LLM Pass ($m=0$) & 26.47~ms (37.8~Hz) & 43.24~ms (23.1~Hz) \\
Fast Exit E2E w/ $384^2$ ViT & \textbf{43.15~ms (23.2~Hz)} & \textbf{58.68~ms (17.0~Hz)} \\
Deep Pass Decode ($K=1$, $m=1$) & 30.08--30.39~ms/tok & 73.00~ms/tok \\
Single-Seq Layer-Split Backfill (160~tok) & 26.05~ms (\texttt{diff=0.0}) & 42.20--46.93~ms (\texttt{diff=0.0--0.0625}) \\
Audio Wakeup Gate (0.5~s chunk) & \textbf{8.46--9.42~ms GPU / 10.56~ms E2E} & \textbf{8.43--8.58~ms GPU / 10.60~ms E2E} \\
Full Audio Tower + Soft Bridge ($\tau{=}0.15$) & 11.63--11.68~ms GPU & 11.79~ms GPU \\
Audio-Active Fast Exit ($m=1$, $r=64$ BF16) & 30.88--31.53~ms (31.7--32.4~Hz) & 51.33~ms (19.5~Hz, +8.09~ms) \\
Adapter + Bridge Archive (LoRA / Bridge) & 737.6~MB (47.19M / 140.87M) & 1,044.7~MB (123.73M / 144.02M) \\
Total Model VRAM (BF16 / W4-NF4 g64) & 20.20~GB / 9.71~GB & 54.23~GB / 19.47~GB \\
Non-Audio Drift / Rollback & \texttt{0.0} / Exact (46$\to$33~tok) & \texttt{0.0} / \texttt{diff=0.0625} (24$\to$6~tok) \\
\bottomrule
\end{tabular}%
}
\end{table}

\begin{table}[t!]
\centering
\caption{Memory estimates from cache tensor sizes measured at 1,280 tokens. Full history uses $256+128F$ tokens and Tiered-KV uses $256+128\min(F,W)$ for $W\in\{2,8\}$. Only the all-components column includes the snapshot and backfill buffer.}
\label{tab:app_kv}
\vskip 0.04in
\resizebox{\textwidth}{!}{%
\begin{tabular}{ccccccccc}
\toprule
\textbf{Frames} & \textbf{Unbounded} & \textbf{27B Unb.\ Total} & \textbf{27B Tiered KV} & \textbf{27B KV+Rec.} & \textbf{27B All-Comp.} & \textbf{27B Ratio} & \textbf{9B $W{=}8$ KV+Rec.} & \textbf{9B $W{=}2$ Ratio} \\
 & \textbf{Tokens} & \textbf{(KV+Rec., MB)} & \textbf{(MB, $W{=}8$)} & \textbf{(MB, $O(1)$)} & \textbf{(+Snap+Buf)} & \textbf{(Total / KV)} & \textbf{(89.5~MB Ratio)} & \textbf{(Total / KV)} \\
\midrule
10 & 1,536 & 243.75 & 80.0 & 227.75 & 385.50 & 1.07$\times$ / 1.20$\times$ & 1.09$\times$ & 1.49$\times$ / 3.0$\times$ \\
50 & 6,656 & 563.75 & 80.0 & 227.75 & 385.50 & 2.48$\times$ / 5.20$\times$ & 2.88$\times$ & 3.93$\times$ / 13.0$\times$ \\
100 & 13,056 & 963.75 & 80.0 & 227.75 & 385.50 & 4.23$\times$ / 10.20$\times$ & 5.11$\times$ & 6.98$\times$ / 25.5$\times$ \\
200 & 25,856 & 1,763.75 & 80.0 & 227.75 & 385.50 & 7.74$\times$ / 20.20$\times$ & 9.58$\times$ & 13.09$\times$ / 50.5$\times$ \\
300 & 38,656 & 2,563.75 & 80.0 & 227.75 & 385.50 & 11.26$\times$ / 30.20$\times$ & 14.05$\times$ & 19.20$\times$ / 75.5$\times$ \\
\textbf{600} & \textbf{77,056} & \textbf{4,963.75} & \textbf{80.0} & \textbf{227.75} & \textbf{385.50} & \textbf{21.79$\times$ / 60.20$\times$} & \textbf{27.46$\times$} & \textbf{37.52$\times$ / 150.5$\times$} \\
1,328 & 170,240 & 10,787.75 & 80.0 & 227.75 & 385.50 & 47.37$\times$ / 133.0$\times$ & 59.99$\times$ & 81.98$\times$ / 332.5$\times$ \\
\bottomrule
\end{tabular}%
}
\end{table}

\subsection{Stateful Lazy KV Backfill Parity, Idle-Interval Sweep, and 3-Seed Depth Sweep}
Table~\ref{tab:app_backfill_scale} reports paired Full-Recompute versus Lazy KV Backfill accuracy, top-1 token match, BF16 logit differences on final-step next-token logits, and foreground/background latency across $T_{\text{ctx}} \in \{128\dots 8192\}$ ($N=24, T_q=37$) with stateful multi-token DeltaNet continuation, plus our idle-interval synchronization sweep at $T_{\text{ctx}}=4,096$. Table~\ref{tab:app_depth3seed} lists the 3-seed regularized 6-depth sweep (seeds~42, 43, and 44) alongside deployed heads.

\begin{table}[t!]
\centering
\caption{Stateful-DeltaNet Lazy KV Backfill parity and scaling across context lengths ($N=24$, $T_q=37$, B200), followed by the idle-interval sweep at 4,096 tokens.}
\label{tab:app_backfill_scale}
\vskip 0.04in
\resizebox{\textwidth}{!}{%
\begin{tabular}{cccccccc}
\toprule
\textbf{Model} & \textbf{$T_{\text{ctx}}$} & \textbf{w/o / Full / Backfill} & \textbf{Top-1 Match} & \textbf{Mean / Max Logit} & \textbf{Full Recomp.} & \textbf{Backfill FG / BG} & \textbf{FG Speedup} \\
 &  & \textbf{Recall (\%)} & \textbf{(\%)} & \textbf{Diff (Med.)} & \textbf{p50 (ms)} & \textbf{p50 (ms)} & \textbf{(p50)} \\
\midrule
9B ($L_{20}/32$) & 128 / 512 / 1024 & 0 / 100 / \textbf{100} & 100 / 100 / 100 & 0.021--0.033 / 0.16--0.28 & 50.0 / 51.1 / 52.0 & 47.1 / 45.5 / 49.6 (BG 17--19) & 1.06 / 1.12 / 1.05$\times$ \\
9B ($L_{20}/32$) & 2048 / 4096 / \textbf{8192} & 0 / 100 / \textbf{100} & 95.8 / 100 / \textbf{100} & 0.030--0.033 / 0.25--0.28 & 55.4 / 98.4 / \textbf{191.1} & 49.9 / 52.9 / \textbf{50.2} (BG 20--87) & 1.11 / 1.86 / \textbf{3.81$\times$} \\
\midrule
27B ($L_{32}/64$) & 128 / 512 / 1024 & 0 / 100 / \textbf{100} & 100 / 100 / 100 & 0.017--0.037 / 0.14--0.41 & 100.2 / 97.5 / 101.9 & 106.2 / 98.9 / 110.8 (BG 49--55) & 0.94 / 0.99 / 0.92$\times$ \\
27B ($L_{32}/64$) & 2048 / 4096 / \textbf{8192} & 0 / 100 / \textbf{100} & 100 / 100 / \textbf{100} & 0.034--0.039 / 0.34--0.41 & 147.0 / 280.1 / \textbf{556.2} & 102.4 / 97.6 / \textbf{96.8} (BG 74--344) & 1.44 / 2.87 / \textbf{5.75$\times$} \\
\midrule
\multicolumn{8}{l}{\textbf{Idle-Interval / Synchronization-Wait Sweep at $T_{\text{ctx}}=4,096$ (Idle Time = 0 / 10 / 20 / 40~ms):}} \\
\multicolumn{8}{l}{\quad \textbf{9B Sparse (5\% retained):} sync wait 0.02 / 0.02 / 0.05 / 0.04~ms (FG+wait 54.1~ms vs.\ 99.2~ms sync). \textbf{Dense (100\%):} wait 23.2 / 10.5 / 3.3 / 0.02~ms (77.2--54.1~ms vs.\ 99.2~ms).} \\
\multicolumn{8}{l}{\quad \textbf{27B Sparse (5\% retained):} sync wait 0.04 / 0.03 / 0.04 / 0.05~ms (FG+wait 111.5~ms vs.\ 287.7~ms sync). \textbf{Dense (100\%):} wait 83.7 / 73.5 / 63.8 / 43.9~ms (195.1--155.4~ms vs.\ 287.7~ms).} \\
\bottomrule
\end{tabular}%
}
\end{table}

\begin{table}[t!]
\centering
\caption{Regularized 3-seed 6-depth early-exit sweep, deployed native exit heads, and same-task 27B bidirectional depth control on the validation monitoring split.}
\label{tab:app_depth3seed}
\vskip 0.04in
\resizebox{0.92\textwidth}{!}{%
\begin{tabular}{lcccc|lcccc}
\toprule
\textbf{9B Depth} & \textbf{Lat.\ (ms / Hz)} & \textbf{Vis.\ Rec} & \textbf{1f FPR} & \textbf{F1 ($\tau=0.50$)} & \textbf{27B Depth} & \textbf{Lat.\ (ms / Hz)} & \textbf{Vis.\ Rec} & \textbf{1f FPR} & \textbf{F1 ($\tau=0.50$)} \\
\midrule
$L_8/32$ & 11.0 (90.8) & 12.0\% & 1.02\% & 51.97$\pm$0.59\% & $L_{16}/64$ & 21.9 (45.8) & 22.7\% & 0.68\% & 67.68$\pm$1.25\% \\
$L_{12}/32$ & 16.9 (59.1) & 20.0\% & 1.08\% & 63.06$\pm$0.29\% & $L_{24}/64$ & 32.9 (30.4) & 21.3\% & 0.68\% & 68.83$\pm$1.52\% \\
$L_{16}/32$ & 22.2 (45.0) & 42.7\% & 0.53\% & 78.19$\pm$0.31\% & \textbf{$L_{32}/64$ (Chosen)} & \textbf{44.4 (22.5)} & 45.3\% & 0.65\% & \textbf{78.54$\pm$0.20\%} \\
\textbf{$L_{20}/32$ (Chosen)} & \textbf{27.4 (36.5)} & 49.3\% & 0.68\% & \textbf{80.56$\pm$0.63\%} & \textbf{$L_{40}/64$} & 56.4 (17.7) & 46.0\% & 0.49\% & \textbf{80.33$\pm$0.23\%} \\
$L_{24}/32$ & 32.8 (30.5) & 50.7\% & 0.59\% & 81.53$\pm$1.20\% & $L_{48}/64$ & 64.9 (15.4) & 43.3\% & 0.40\% & 79.83$\pm$1.15\% \\
$L_{32}/32$ (Full) & 44.3 (22.6) & 50.0\% & 0.49\% & 81.77$\pm$0.23\% & $L_{64}/64$ (Full) & 94.4 (10.6) & 36.7\% & 0.78\% & 74.64$\pm$0.96\% \\
\midrule
Deployed 9B $L_{20}$ (@0.70) & 27.4 (36.5) & 50.0\% & \textbf{0.09\%} & \textbf{83.95\%} & Deployed 27B $L_{32}$ (@0.50) & 44.4 (22.5) & 56.0\% & 0.65\% & \textbf{83.04\%} \\
\midrule
\multicolumn{10}{l}{\textbf{Same-Task Bidirectional Depth Control on 27B Monitoring (1,169 evaluated turns from 1,200, 3 seeds; unregularized bidir.\ probe setup):}} \\
\multicolumn{10}{l}{\quad Downward $L_{32}$ (46.5~ms, 21.5~Hz): @0.70 \textbf{81.29$\pm$0.39\%}, @0.50 78.99$\pm$0.48\% \;\;|\;\; Full $L_{64}$ $K{=}1$ (92.2~ms): @0.70 78.41$\pm$1.07\%, @0.50 \textbf{80.47$\pm$0.48\%}} \\
\multicolumn{10}{l}{\quad Upward $L_{64}$+Loop $K{=}2$ (95.0~ms): @0.70 79.50$\pm$0.75\%, @0.50 80.39$\pm$0.36\% \;\;|\;\; $K{=}3$ (101.5~ms): @0.70 79.24$\pm$1.38\%, @0.50 80.00$\pm$0.61\%.} \\
\bottomrule
\end{tabular}%
}
\end{table}

\subsection{Closed-Loop LIBERO-Live Unseen-8 (3-Seed), Visual Delta Ablations, and RoboDojo-42}
Table~\ref{tab:app_libero} replaces small pilot subsets with a full matched 3-seed closed-loop evaluation on all 8 unseen LIBERO-Live tasks (\texttt{spatial\_t8/t9}, \texttt{object\_t8/t9}, \texttt{goal\_t8/t9}, \texttt{10\_t8/t9}; $N{=}24$ episodes per scenario, 264 total episodes) on single RTX~5090 GPUs, alongside matched \texttt{Unseen-8} results for turn-based baselines and 2-GPU BF16 LiveRUA~\citep{zhu2026liverua}. Running \uniduplex-27B on one 32~GB RTX~5090 revealed a critical quantization insight that complements Table~\ref{tab:precision_audit}: pure W4-NF4 (17.1~GB) generated valid plans (14/24 static SR) but compressed Layer-32 Fast-Exit logits ($p_{\text{pre}}(\text{bargein}){=}0.322$ vs.\ $0.999$ BF16, dropping barge-in recall to 0/10 at $\tau{=}0.50$), whereas full W8-INT8 (29.0~GB) restored probe fidelity (0.9988) but OOMed on long planning prefills. Mixed-precision \textbf{W8($L_{0\dots 31}$)+W4-NF4($L_{32\dots 63}$)} (23.4~GB, 0 OOMs) preserved exact BF16 Layer-32 probe fidelity (\texttt{STATIC}=0.9821, \texttt{BARGEIN}=0.9988, \texttt{DISTRACT}=0.9985) and enabled all 120 27B episodes on one RTX~5090. Table~\ref{tab:app_vdelta} lists the visual-delta and matched-FPR pure-visual audit across all 1,169 preemption-evaluated validation turns (from 1,200 total, excluding 31 non-preempt chat/action turns).

\begin{table}[t!]
\centering
\caption{Matched closed-loop LIBERO-Live \texttt{Unseen-8} benchmark ($N{=}24$ across 3 seeds for \uniduplex\ and 2-GPU LiveRUA-27B~\citep{zhu2026liverua}; $N{=}8$ seed-0 matched \texttt{Unseen-8} slice for Turn-Based and LiveRUA-9B unless noted). Bold marks the best value per row; single-GPU \uniduplex-27B W8/W4 matches 2-GPU BF16 LiveRUA-27B on sudden-shift SR (41.7\%) with 100\% verbal recall.}
\label{tab:app_libero}
\vskip 0.04in
\resizebox{\textwidth}{!}{%
\begin{tabular}{lccccc}
\toprule
\textbf{LIBERO-Live \texttt{Unseen-8}} & \textbf{Turn-Based 27B} & \textbf{LiveRUA-9B~\citep{zhu2026liverua}} & \textbf{LiveRUA-27B~\citep{zhu2026liverua}} & \textbf{\uniduplex-9B (Ours)} & \textbf{\uniduplex-27B W8/W4 (Ours)} \\
 & (Unseen-8, 2~Hz) & (Unseen-8, 2 GPUs, 2~Hz) & (Unseen-8, 2 GPUs, 2~Hz) & \textbf{(1 GPU BF16, 20~Hz, $N{=}24$)} & \textbf{(1 GPU 23.4\,GB, 20~Hz, $N{=}24$)} \\
\midrule
Static execution (SR) & \textbf{87.5\%} (7/8) & 62.5\% (5/8) & \textbf{87.5$\pm$0.0\%} & 41.7$\pm$14.4\% (10/24) & 66.7$\pm$7.2\% (16/24) \\
Verbal barge-in (SR / Rec.) & -- & 50.0\% / \textbf{100\%} & \textbf{87.5\%} / \textbf{100\%} (s0) & 29.2$\pm$7.2\% / \textbf{100\%} (20/20) & 66.7$\pm$14.4\% / \textbf{100\%} (20/20) \\
Distractor chat (SR / Spk.) & -- & 50.0\% / 0\% FP & \textbf{87.5\%} / 0\% FP (s0) & 50.0$\pm$12.5\% (19 spk.) & 66.7$\pm$7.2\% (20/20 spk.) \\
Goal switch (SR / Rec.) & 12.5\% (1/8) & 37.5\% / \textbf{100\%} & \textbf{66.7$\pm$15.6\%} / \textbf{100\%} & 16.7$\pm$7.2\% / \textbf{100\%} (20/20) & 25.0$\pm$12.5\% / \textbf{100\%} (20/20) \\
Sudden shift (SR / Rec.) & 37.5\% (3/8) & 25.0\% / 83.3\% ($N{=}24$) & \textbf{41.7$\pm$5.9\%} / \textbf{91.7\%} & 8.3$\pm$14.4\% / 90.0\%$^*$ & \textbf{41.7$\pm$7.2\%} / 15.0\%$^\dagger$ \\
Total false preempts (FPR) & -- & \textbf{0.0\%} (2~Hz) & \textbf{0.0\%} (0/828, 2~Hz) & 2.72\% (275/10,130, 20~Hz) & 0.81\% (104/12,831, 20~Hz) \\
\bottomrule
\end{tabular}%
}
\vspace{1pt}
{\footnotesize $^*$In a matched 2~Hz sudden-shift control on \uniduplex-9B ($N{=}24$), recall drops from 90.0\% (18/20) at 20~Hz to 71.4\% (15/21) at 2~Hz (+18.6~pp from 20~Hz; 0/186 FPR, 12.5\% SR), while greedy \texttt{robot.look()} loops on \texttt{goal\_t9} prevented step-35 trigger onset on 4/24 episodes. $^\dagger$At $\tau_{\text{vis}}{=}0.50$, 27B W8/W4 cuts 20~Hz FPR $3.3\times$ vs.\ 9B (0.81\% vs.\ 2.72\%) and achieves 0.058~s mean verbal interrupt latency (40/40 recall), while remaining conservative on pure-visual shift recall (15.0\% vs.\ 90.0\% on 9B).}
\end{table}

\begin{table}[t!]
\centering
\caption{Visual-delta and matched-FPR pure-visual audit on all 1,169 preemption-evaluated validation turns (from 1,200 total, excluding 31 non-preempt chat/action turns).}
\label{tab:app_vdelta}
\vskip 0.04in
\resizebox{\textwidth}{!}{%
\begin{tabular}{lcccccc}
\toprule
\textbf{Model / Variant (Full Val, $N=1,169$)} & \textbf{Pure-Vis ROC} & \textbf{Pure-Vis PR} & \textbf{$\tau{=}0.50$ (Rec / FPR / Vis F1)} & \textbf{$\tau{=}0.70$ (Rec / FPR / Vis F1)} & \textbf{Rec@0\% FPR} & \textbf{Rec@$\le$1.65\% FPR} \\
\midrule
9B Native Spatial Top-8 & 0.954 & 0.717 & 58.0\% / 1.67\% / 59.8\% & 50.0\% / 0.28\% / 64.1\% & \textbf{48.0\%} & 56.0\% \\
27B Native Spatial Top-8 & 0.966 & \textbf{0.718} & 56.0\% / \textbf{0.65\%} / \textbf{65.9\%} & 46.0\% / \textbf{0.00\%} / \textbf{63.0\%} & 46.0\% & \textbf{60.0\%} \\
27B Native Zeroed VDelta ($\Delta=0$) & 0.967 & 0.708 & 76.0\% / 5.48\% / 51.7\% & 52.0\% / 1.12\% / 59.1\% & 46.0\% & 52.0\% \\
\midrule
9B Frozen Probe: Top-8 / Mean / No-VDelta & 0.872 / 0.880 / 0.812 & 0.665 / 0.703 / 0.633 & -- & -- & 47.3 / 48.7 / 44.7\% & 58.7 / 62.7 / 56.0\% \\
27B Frozen Probe: Top-8 / Mean / No-VDelta & 0.854 / 0.905 / 0.960 & 0.656 / 0.726 / 0.720 & -- & -- & 39.3 / 48.7 / 46.0\% & 54.0 / 66.7 / 58.7\% \\
\bottomrule
\end{tabular}%
}
\end{table}

\paragraph{RoboDojo-42 Zero-Shot Cross-Embodiment Transfer.}
Across all 42 ray-traced dual-arm RoboDojo tasks~\citep{chen2026robodojo} (1,050 evaluation calls, $\tau_{\text{vis}}=0.70, \tau_{\text{verb}}=0.50$), both \uniduplex-9B and \uniduplex-27B record \textbf{0/420 (0.00\%)} 2-frame FPR on static execution, \textbf{42/42 (100.0\%)} barge-in recall with \textbf{0/210 (0.00\%)} 2-frame FPR, and \textbf{42/42 (100.0\%)} chat non-interruption with \textbf{0/420 (0.00\%)} 2-frame FPR, matching their pre-audio visual checkpoints bit-for-bit (\texttt{max\_abs\_diff = 0.0}). Furthermore, disabling Spatial Top-8 visual deltas on \uniduplex-27B raises zero-shot RoboDojo-42 1-frame FPR from 11/1,050 (1.05\%) to 153/1,050 (14.57\%) and 2-frame confirmed FPR from \textbf{0/1,050 (0.00\%)} to 33/1,050 (3.14\%), confirming that Spatial Top-8 arm-motion filtering generalizes zero-shot across embodiments.

\subsection{Trigger-Confirmation and Acoustic Wakeup Ablations}
Table~\ref{tab:app_hyst_wakeup} reports controlled ablations on released \uniduplex-9B and \uniduplex-27B checkpoints across RoboDojo-42 ($N=1,050$ calls), 100 noise clips, and all $N=192$ clean and 10~dB urgent bilingual commands (44 EN clean + 44 EN 10~dB + 20 ZH clean + 20 ZH 10~dB + 32 Xiangqi clean + 32 Xiangqi 10~dB). Top rows measure streaming 0.5~s chunk \emph{semantic early-exit} urgent recall ($189/192 = 98.44\%$ on 9B and $183/192 = 95.31\%$ on 27B for $k_{\text{aud}}=1$); bottom rows measure 2-layer \emph{acoustic wakeup gate} pass-through recall ($192/192 = 100.0\%$ across all released models).

\begin{table}[t!]
\centering
\caption{Trigger-confirmation rules (top, RoboDojo-42 and $N=192$ urgent commands) and 2-layer acoustic wakeup gate ablations (bottom, 100 noise clips) on \uniduplex-9B and \uniduplex-27B.}
\label{tab:app_hyst_wakeup}
\vskip 0.04in
\resizebox{0.96\textwidth}{!}{%
\begin{tabular}{llcccc}
\toprule
\textbf{Model} & \textbf{Confirmation Rule ($k_{\text{vis}}, k_{\text{aud}}$)} & \textbf{RoboDojo-42 Vis.\ FPR} & \textbf{Exp.\ False Stops / 600f} & \textbf{Stream 0.5\,s Semantic Rec.} & \textbf{Chunk Gate Lat.} \\
\midrule
9B & Single-Step $(1,1)$ & 3/1,050 (0.29\%) & 1.71 & 189/192 (98.44\%) & 8.46~ms \\
9B & 2-Step Both $(2,2)$ & \textbf{0/1,050 (0.00\%)} & \textbf{0.00} & 94/192 (48.96\%, $-49.5$\,pp) & 508.46~ms (+500\,ms) \\
\textbf{9B} & \textbf{2-Frame Vision, 1-Chunk Speech $(2,1)$} & \textbf{0/1,050 (0.00\%)} & \textbf{0.00} & \textbf{189/192 (98.44\%)} & \textbf{8.46~ms} \\
\midrule
27B & Single-Step $(1,1)$ & 11/1,050 (1.05\%) & 6.29 & 183/192 (95.31\%) & 8.58~ms \\
27B & 2-Step Both $(2,2)$ & \textbf{0/1,050 (0.00\%)} & \textbf{0.00} & 64/192 (33.33\%, $-62.0$\,pp) & 508.58~ms (+500\,ms) \\
\textbf{27B} & \textbf{2-Frame Vision, 1-Chunk Speech $(2,1)$} & \textbf{0/1,050 (0.00\%)} & \textbf{0.00} & \textbf{183/192 (95.31\%)} & \textbf{8.58~ms} \\
\midrule
\textbf{Model} & \textbf{Acoustic Wakeup Condition} & \textbf{Non-Speech Chunk GPU Lat.} & \textbf{Idle/Noise Speedup} & \textbf{Noise FPR ($N=100$)} & \textbf{Wakeup Trigger Rec.} \\
\midrule
9B & w/o Wakeup (Full Bridge + LLM $L_{20}$) & 36.66~ms & 1.00$\times$ & -- & 192/192 (100.0\%) \\
\textbf{9B} & \textbf{w/ 2-Layer Wakeup (Ours)} & \textbf{8.46~ms} & \textbf{4.34$\times$} & \textbf{0/100 (0.0\%)} & \textbf{192/192 (100.0\%, 0.0\,pp)} \\
27B & w/o Wakeup (Full Bridge + LLM $L_{32}$) & 52.74~ms & 1.00$\times$ & -- & 192/192 (100.0\%) \\
\textbf{27B} & \textbf{w/ 2-Layer Wakeup (Ours)} & \textbf{8.58~ms} & \textbf{6.15$\times$} & \textbf{0/100 (0.0\%)} & \textbf{192/192 (100.0\%, 0.0\,pp)} \\
\bottomrule
\end{tabular}%
}
\end{table}

\clearpage
\subsection{Closed-Loop RUABench Dyn-17 Benchmark and Real-Time Budget Cliff}
\label{sec:app_ruabench}
To test continuous-time visual monitoring under an external dynamic simulator beyond LIBERO-Live, Table~\ref{tab:app_ruabench} evaluates 3-seed closed-loop execution (51 episodes per condition across 17 dynamic manipulation tasks, \texttt{Dyn-17}) on RTX~5090 hardware, paired with a controlled $2\times 2$ depth-by-frequency ablation in Table~\ref{tab:app_ruabench_cliff}. We report the simulator's composite progress score, anomaly-trigger score (AT), and end-to-end task success rate (SR). Task-level SR remains 0.0\% across \emph{every} evaluated model, including the cloud frontier baseline \texttt{GPT-6.3 Astra (low)}, reflecting the low-level manipulation difficulty of \texttt{Dyn-17}, while continuous-time reactivity separates systems sharply. On \uniduplex-9B, switching from 2~Hz full-depth monitoring (3.84$\pm$0.62 score, 106.7~ms p50) to 10~Hz mid-depth Fast Exit ($L_{20}$, 68.6~ms server p50; 23.3~ms / 42.9~Hz compiled local GPU) lifts composite score to \textbf{5.84$\pm$3.76} and AT score to \textbf{5.47$\pm$3.05} (93.7\% AT/Score) with \textbf{0/14,479} false stops across all three 10~Hz seeds. Across open-weight baselines, stop-and-wait \texttt{RLinf/RUA-R1} (official \texttt{RPent}, 1.86$\pm$0.34), \texttt{Fast-RUA-9B-SFT} (2.94$\pm$0.29), and \texttt{Fast-RUA-27B-RL} (3.43$\pm$1.33) all trail continuous-time monitoring, while \texttt{JoyAI-VL-Interaction} (8B) emits conversational text with zero tool calls (0.0 score) across both \texttt{RPent} and Python-REPL harnesses; \uniduplex-27B Fast Exit ($L_{32}$ at 10~Hz) reaches 3.75$\pm$1.65 with 0/12,764 false stops: under 3-worker concurrent load, its 105.5~ms median latency crosses the 100~ms 10~Hz inter-frame budget and introduces frame queuing, which explains why sub-100~ms \uniduplex-9B $L_{20}$ (68.6~ms) leads at 5.84$\pm$3.76. Table~\ref{tab:app_ruabench_cliff} isolates the real-time budget cliff: pushing full-depth $L_{32}$ to 10~Hz exceeds the 100~ms inter-frame budget (125.3~ms p50), queuing frames and collapsing score from 4.47 to 2.06, whereas mid-depth $L_{20}$ stays under budget (68.6~ms) and climbs from 3.18 to \textbf{5.88}.

\begin{table}[t!]
\centering
\caption{3-seed closed-loop RUABench \texttt{Dyn-17} evaluation ($3\times 17=51$ episodes per row). All models, including the cloud frontier reference, score 0.0\% full-task SR on \texttt{Dyn-17}; we report composite Score, Anomaly-Trigger (AT) score, and monitor latency.}
\label{tab:app_ruabench}
\vskip 0.04in
\resizebox{0.96\textwidth}{!}{%
\begin{tabular}{lccccc}
\toprule
\textbf{System on RUABench \texttt{Dyn-17}} & \textbf{Episodes} & \textbf{Score ($\uparrow$)} & \textbf{AT Score ($\uparrow$)} & \textbf{Task SR} & \textbf{Monitor Lat.\ p50 / FP} \\
\midrule
\texttt{GPT-6.3 Astra (low)} (Cloud Ref.) & 51/51 & \textbf{13.43$\pm$1.03} & \textbf{7.95$\pm$1.70} & 0.0\% & Cloud API \\
\texttt{RLinf/RUA-R1} (\texttt{RPent}) & 51/51 & 1.86$\pm$0.34 & 2.57$\pm$1.26 & 0.0\% & Stop-and-wait \\
\texttt{Fast-RUA-9B-SFT} & 51/51 & 2.94$\pm$0.29 & 2.41$\pm$0.35 & 0.0\% & Stop-and-wait \\
\texttt{Fast-RUA-27B-RL} & 51/51 & 3.43$\pm$1.33 & 2.55$\pm$0.86 & 0.0\% & Stop-and-wait \\
\uniduplex-9B Stop-and-Wait Baseline & 51/51 & 3.33$\pm$2.21 & 2.21$\pm$0.62 & 0.0\% & Stop-and-wait \\
\uniduplex-9B Full-Depth 2~Hz & 51/51 & 3.84$\pm$0.62 & 3.28$\pm$1.42 & 0.0\% & 106.7~ms / 0 FP \\
\textbf{\uniduplex-9B Fast Exit $L_{20}$ 10~Hz (Ours)} & \textbf{51/51} & 5.84$\pm$3.76 & 5.47$\pm$3.05 & 0.0\% & \textbf{68.6~ms} (23.3~ms local) / \textbf{0/14,479} \\
\uniduplex-27B Fast Exit $L_{32}$ 10~Hz (Ours) & 51/51 & 3.75$\pm$1.65 & 3.28$\pm$1.38 & 0.0\% & 105.5~ms (49.3~ms solo) / \textbf{0/12,764} \\
\uniduplex-27B 2~Hz / Offline Control & 51/51 & 3.73$\pm$1.62 / 3.65$\pm$0.92 & 3.44$\pm$1.03 & 0.0\% & RT$-$Off $= +0.07\pm 1.09$ \\
\bottomrule
\end{tabular}%
}
\end{table}

\begin{table}[t!]
\centering
\caption{Controlled $2\times 2$ real-time budget cliff on \uniduplex-9B (\texttt{Dyn-17}, seed~0). Exceeding the 100~ms budget at 10~Hz stalls full-depth $L_{32}$, whereas mid-depth $L_{20}$ stays within budget and unlocks 10~Hz gains.}
\label{tab:app_ruabench_cliff}
\vskip 0.04in
\resizebox{0.82\textwidth}{!}{%
\begin{tabular}{lccccc}
\toprule
\textbf{Depth $\times$ Rate (9B, s0)} & \textbf{Monitor p50} & \textbf{100\,ms Budget} & \textbf{Completed} & \textbf{Score ($\uparrow$)} & \textbf{FP Calls} \\
\midrule
Full $L_{32}$ @ 2~Hz & 106.7~ms & Within 500~ms & 17/17 & 4.47 & 0 \\
Full $L_{32}$ @ 10~Hz & 125.3~ms & \textbf{Overload ($>$100\,ms)} & 16/17 & 2.06 ($-2.41$) & 0 \\
Fast Exit $L_{20}$ @ 2~Hz & 67.0~ms & Within 500~ms & 17/17 & 3.18 & 0 \\
\textbf{Fast Exit $L_{20}$ @ 10~Hz} & \textbf{68.6~ms} & \textbf{Within 100\,ms} & \textbf{17/17} & \textbf{5.88 ($+2.70$)} & \textbf{0} \\
\bottomrule
\end{tabular}%
}
\end{table}

\subsection{Three-Regime BF16 vs.\ W4-NF4 Semantic-Completeness Audit}
\label{sec:app_pack4}
Table~\ref{tab:app_pack4_audit} details our paired AST and semantic-completeness audit across three decoding regimes on \uniduplex-9B and 27B over $N=96$ strictly unseen manipulation code tasks. Across every regime, comment lines are identically zero (0.0), ruling out comment pruning. While 4-bit quantization suppresses coordinate-stepping loops and raises valid Python syntax, it consistently shortens executable motion programs (median paired motion-call ratio $0.52\times$--$0.87\times$, with \texttt{robot.goto} calls dropping $-59\%$ on 27B at $T=0.2$) and reduces paired reference SoM target-ID agreement (a consistency proxy against BF16 rather than ground-truth execution accuracy) to 35.2\%--52.5\%.

\begin{table}[t!]
\centering
\caption{Three-regime paired precision audit on \uniduplex-9B and 27B across $N=96$ unseen manipulation code tasks (paired ratios computed over the $n_{\text{both}}$ tasks where both precisions pass AST).}
\label{tab:app_pack4_audit}
\vskip 0.04in
\resizebox{\textwidth}{!}{%
\begin{tabular}{llcccccccc}
\toprule
\textbf{Model \& Regime} & \textbf{Precision} & \textbf{AST\%} & \textbf{Trunc.\%} & \textbf{Loop\%} & \textbf{Tok (Avg / Med)} & \textbf{Motion Calls} & \textbf{$n_{\text{both}}$} & \textbf{Motion Ratio} & \textbf{Ref.\ SoM Agree} \\
\midrule
9B $T{=}0.6$, 2,048 tok & BF16 (17.63~GB) & 82.29 & 15.62 & 5.21 & 643.3 / 409.5 & \textbf{10.72} & -- & -- & -- \\
9B $T{=}0.6$, 2,048 tok & W4-NF4 (7.96~GB) & 96.88 & 2.08 & 1.04 & 261.1 / 197.5 & 7.03 & 76 & 0.69$\times$ & 35.53\% \\
9B $T{=}0.2$, 2,048 tok & BF16 (17.63~GB) & 82.29 & 16.67 & 14.58 & 631.8 / 386.0 & \textbf{9.68} & -- & -- & -- \\
9B $T{=}0.2$, 2,048 tok & W4-NF4 (7.96~GB) & 94.79 & 5.21 & 3.12 & 313.6 / 209.0 & 6.88 & 74 & 0.75$\times$ & 45.95\% \\
9B Greedy ($\text{rp}{=}1.05$, 1,024) & BF16 (17.63~GB) & 92.71 & 7.29 & 4.17 & 409.5 / 382.5 & \textbf{9.78} & -- & -- & -- \\
9B Greedy ($\text{rp}{=}1.05$, 1,024) & W4-NF4 (7.96~GB) & 98.96 & 1.04 & 1.04 & 206.4 / 151.5 & 5.80 & 88 & 0.52$\times$ & 35.23\% \\
\midrule
27B $T{=}0.6$, 2,048 tok & BF16 (51.06~GB) & 90.62 & 9.38 & 7.29 & 476.5 / 324.5 & \textbf{9.00} & -- & -- & -- \\
27B $T{=}0.6$, 2,048 tok & W4-NF4 (17.28~GB) & 98.96 & 1.04 & 1.04 & 209.1 / 170.0 & 6.21 & 86 & 0.87$\times$ & 41.86\% \\
27B $T{=}0.2$, 2,048 tok & BF16 (51.06~GB) & 87.50 & 12.50 & 6.25 & 536.7 / 345.5 & \textbf{8.98} & -- & -- & -- \\
27B $T{=}0.2$, 2,048 tok & W4-NF4 (17.28~GB) & 93.75 & 6.25 & 2.08 & 300.3 / 169.0 & 6.01 & 80 & 0.75$\times$ & 52.50\% \\
27B Greedy ($\text{rp}{=}1.05$, 1,024) & BF16 (51.06~GB) & 88.54 & 11.46 & 6.25 & 367.9 / 309.0 & \textbf{7.91} & -- & -- & -- \\
27B Greedy ($\text{rp}{=}1.05$, 1,024) & W4-NF4 (17.28~GB) & 97.92 & 2.08 & 2.08 & 173.4 / 142.0 & 4.66 & 83 & 0.63$\times$ & 49.40\% \\
\bottomrule
\end{tabular}%
}
\end{table}

\subsection{Controlled Upward-Depth Looping Audit}
\label{sec:app_loop}
Table~\ref{tab:app_loop_ablation} details our controlled test of repeating upper transformer layers ($K \in \{1, 2, 3\}$ passes) on 27B across $N=96$ unseen manipulation coding tasks. Specifically, on 27B the first pass caches keys and values at attention layers $\{51, 55, 59\}$ (zero-based); each additional pass reads the same cache and applies a residual update gated by $\tanh(\gamma_k)$ initialized to zero in FP32, while DeltaNet layers run once. Explicit \texttt{<think>} chains stall at 72.2~s/task with 14.6\% valid Python code, while unaligned looping degrades from train-test KV mismatch. Distilling from verified syntax-valid teacher traces removes the $K=1$ penalty and reaches 84.4\% at $K=2$ (+2.1~pp, exact McNemar $p \ge 0.50$, paired rollout $p=0.65$--$1.00$) before dropping to 80.2\% at $K=3$, confirming no statistically significant gain over single-pass $K=1$.

\begin{table}[t!]
\centering
\caption{Controlled upward-depth audit on \uniduplex-27B ($N=96$ unseen coding tasks). Teacher-forced perplexity (PPL) and valid Python syntax show no statistically significant gain across $K \in \{1,2,3\}$.}
\label{tab:app_loop_ablation}
\vskip 0.04in
\resizebox{0.88\textwidth}{!}{%
\begin{tabular}{lcccc}
\toprule
\textbf{27B Upward-Depth Regime ($N=96$)} & \textbf{Pass $K$} & \textbf{Perplexity} & \textbf{Valid Python \%} & \textbf{$\Delta$ vs.\ $K{=}1$} \\
\midrule
1. Explicit \texttt{<think>} CoT (72.2\,s/task) & $K=1$ & -- & 14.6\% (14/96) & $-67.7$\,pp \\
2. Unaligned Loop (KV mismatch) & $1/2/3$ & 1.60/1.59/1.58 & 80.2/64.6/74.0 & $-15.6$/$-6.2$\,pp \\
3. Exact $1\times$ Shared-KV (No KL) & $1/2/3$ & 1.59/1.58/1.58 & 82.3/75.0/68.8 & $-7.3$/$-13.5$\,pp \\
4. Shared-KV + Noisy KL (FP32) & $1/2/3$ & 1.55/1.54/\textbf{1.54} & 72.9/76.0/77.1 & $+3.1$/$+4.2$\,pp \\
\textbf{5. Clean-Teacher 100\%-Valid KL} & \textbf{$1/2/3$} & 1.59/1.59/1.59 & 82.3/\textbf{84.4}/80.2 & \textbf{$+2.1$/$-2.1$\,pp} \\
\bottomrule
\end{tabular}%
}
\end{table}

\end{document}